\pdfoutput=1

\documentclass[11pt]{article}

\usepackage[preprint]{acl}

\usepackage{times}
\usepackage{latexsym}

\usepackage[T1]{fontenc}

\usepackage[utf8]{inputenc}

\usepackage{microtype}
\usepackage{subcaption}
\usepackage{inconsolata}

\usepackage{graphicx}
\usepackage{booktabs}
\usepackage{multirow}
\usepackage{comment}
\usepackage{amsmath}
\usepackage{makecell}
\usepackage{listings}
\usepackage{amssymb}
\usepackage{tcolorbox}
\usepackage{tabularx,array}
\usepackage{wrapfig}
\usepackage{tikz}
\usepackage[normalem]{ulem}
\definecolor{segA}{HTML}{FBE3C6}   
\definecolor{segB}{HTML}{D6E6F7}   
\definecolor{errred}{HTML}{B03A2E}
\usepackage[textsize=scriptsize]{todonotes}

\DeclareRobustCommand{\seg}[2]{{\setlength{\fboxsep}{1pt}\colorbox{#1}{\strut #2}}}
\newcommand{\errul}[1]{\textcolor{errred}{\underline{\textcolor{black}{#1}}}}

\newcommand{\circnum}[2][black]{%
  \tikz[baseline=(n.base)]\node[circle, fill=#1, text=white,
    inner sep=0.8pt, minimum size=1em, font=\scriptsize\bfseries\sffamily] (n) {#2};}

\title{Quality- and Difficulty-Aware Data Selection for Multilingual Extraction}

\author{Duong Minh Le, Wei Xu, Alan Ritter \\
Georgia Institute of Technology \\
\texttt{dminh6@gatech.edu}, \texttt{\{wei.xu, alan.ritter\}@cc.gatech.edu}
}

\begin{document}
\maketitle

\begin{abstract}

Training on translated data is widely used to improve multilingual capabilities, particularly for low-resource languages. However, translated data can contain noise, making effective data selection crucial. While data quality can help identify noisy instances, it does not indicate how informative an instance is for learning. We therefore propose selecting translated data by jointly considering data quality and example difficulty. We study this approach in extraction tasks, where predictions are made over words or phrases and must be precisely grounded in the input text. Such tasks pose a particular challenge for translation: label annotations may become invalid after translation even when sentence-level translation quality is high. We find that standard machine translation metrics fail to capture such errors, motivating the use of label transfer accuracy, which we assess using an LLM-as-a-judge. We evaluate our selection strategies by fine-tuning an LLM on English extraction tasks and their translations into 20 languages. Our results show that selection based on quality alone generally outperforms random selection, while additionally prioritizing high-quality instances within a target difficulty range yields further improvements on 8 evaluation datasets. Finally, fine-tuning on translated data remains beneficial even for LLMs with strong multilingual capabilities, outperforming few-shot prompting on 6 of 8 datasets. \footnote{Project page: \url{https://github.com/duonglm38/MTDataSelection}}


\end{abstract}

\section{Introduction}

While earlier language models were largely English-centric and suffered from the ``curse of multilinguality'' \citep{conneau-etal-2020-unsupervised, chang-etal-2024-multilinguality, blevins-etal-2024-breaking}, newer models have substantially narrowed the performance gap between English and other languages.  Given this progress, it is unclear whether and to what extent translating English training data into lower-resource languages, a traditional approach to improving multilingual performance, still benefits today's LLMs.

\begin{figure*}
    \centering
    \includegraphics[width=0.98\linewidth]{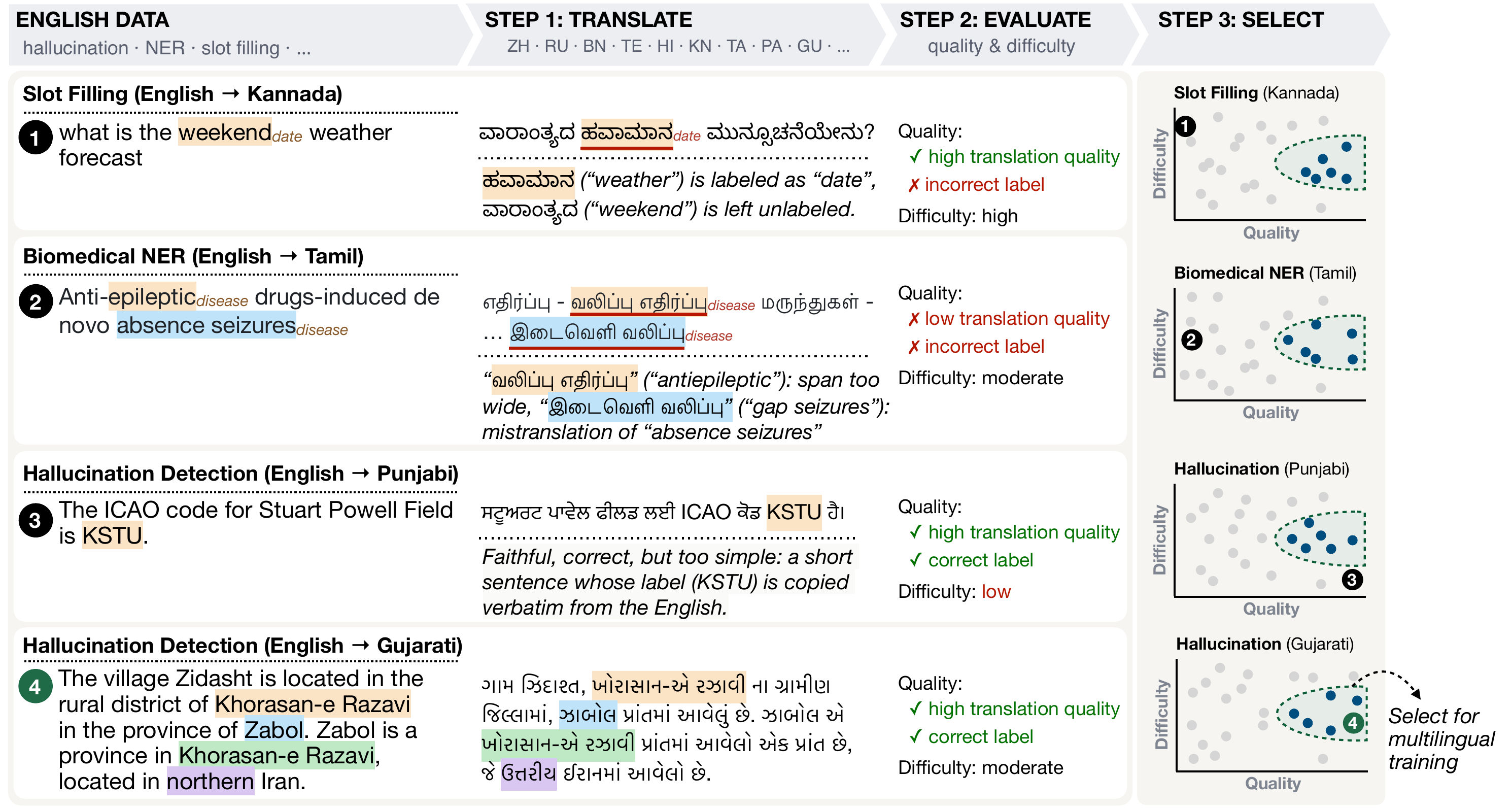}
    \caption{Overview of our quality- and difficulty-aware selection of translated training data. English data is translated into many languages, and each translated example is scored for quality (translation quality and label correctness) and difficulty. For each task–language pair, we retain high-quality translated examples within a target difficulty range (dashed green region), and combine the selected subsets across all pairs for multilingual fine-tuning. We show one translated example for each task–language pair and its position in the corresponding quality–difficulty space; matching colors (e.g., \seg{segA}{weekend}) link each English label to its counterpart in the translation, and \errul{red underlines} mark labeling errors. \circnum{1} is discarded due to an incorrect label; \circnum{2} is discarded because translation errors also corrupt its labels; \circnum{3} has high quality but is too simple; and \circnum[green!50!black]{4} is selected.}
    \label{fig:overview}
    \vspace{-0.5cm}
\end{figure*}

In this paper, we revisit translation-based training \citep{chen-etal-2023-frustratingly,le2024constrained,parekh-etal-2024-contextual}, with a particular focus on extraction tasks (Figure \ref{fig:overview}) that \textit{require locating specific words or phrases that convey target information}, such as personal disclosures \citep{dou-etal-2024-reducing}, hateful expressions \citep{mathew2021hatexplain}, or hallucinated details \citep{vazquez-etal-2025-semeval}. These tasks demand both semantic understanding and sensitivity to language-specific lexical, morphological, and syntactic patterns, which translated data may or may not faithfully capture. Moreover, annotated spans may get misaligned, reordered, split, or lost entirely during translation. At the same time, the high cost of word- and phrase-level annotation makes translation an especially valuable option for these tasks. 

We find that translated data continues to improve multilingual performance across tasks, but benefits depend critically on data selection (\S \ref{sec:data-filtering}), raising the question of which translated examples are worth retaining. We argue that effective data selection should consider two complementary dimensions: \textit{data quality}, which determines whether an example provides reliable supervision, and \textit{example difficulty}, which reflects its informativeness for learning. We therefore propose a data selection strategy that jointly considers these two dimensions.


For data quality, prior work on general instruction tuning often uses reference-free machine translation metrics to filter translated data, discarding instances with low estimated translation quality \citep{zhang-etal-2024-enhancing-multilingual}. However, we find that these metrics are insufficient to reliably predict downstream performance on extraction tasks, as translated sentences can retain high overall quality while their annotations become invalid (\S \ref{subsec:quality_analysis}). To capture an additional dimension of data quality, we introduce label transfer accuracy, assessed using an LLM-as-a-judge to determine whether annotated segments are correctly located in the translated text. We find that label transfer accuracy correlates strongly with downstream performance in settings where MT metrics fail, particularly for mid- and high-resource languages, where translation quality is uniformly high but label errors vary.

Beyond data quality, we further consider example difficulty as an indicator of how informative a translated example is for learning. High data quality does not necessarily translate into training informativeness: shorter and simpler sentences are both easier to translate and easier to transfer labels (example \circnum{3} in Figure \ref{fig:overview}), so quality-based selection may concentrate the training set on instances that the model already handles. To measure difficulty, we fine-tune a multilingual model on the English data and compute the loss of each translated instance under this model. Because the final model is trained on the English data together with selected translations in all target languages, this loss measures how much information a translated instance provides beyond what is already well covered by the English supervision. Difficulty alone is nonetheless ambiguous: a high loss may reflect a poor translation, an incorrect transferred label (example \circnum{1} in Figure \ref{fig:overview}), or an instance that is rare or difficult to learn \citep{mindermann2022prioritized}. Quality and difficulty are therefore complementary: quality filtering removes unreliable instances, allowing difficulty to better identify informative ones. We combine the two signals by weighting each instance's quality by a function of its difficulty that favors a target range. Across the 8 downstream datasets, we find that this strategy outperforms quality-based selection alone on all of them, often requiring less translated data.
Finally, we investigate whether training on translated data remains beneficial compared to few-shot prompting using Gemma-3 models \citep{team2025gemma} at different scales. For the 4B and 12B models, translate-train outperforms few-shot prompting on 6 of the 8 datasets (Figure \ref{fig:modelsize-results}). The two exceptions are extractive QA and hate speech detection, where few-shot prompting performs comparably or better. For extractive QA, LLMs may already have strong capabilities on this common task, leaving less room for improvement through translated supervision. For hate speech detection, hateful expressions are often language-specific, making their intent difficult to preserve through translation and potentially reducing the reliability of translated supervision. These findings show that even for LLMs with strong multilingual abilities, translate-train remains an effective strategy that complements few-shot prompting.

\section{Problem Statement}

In this section, we discuss the task formulation and the problem of selecting translated training data.

\subsection{Background: Multilingual SFT and Label Projection}
\label{subsec:background}

Supervised fine-tuning (SFT) on task-specific data can yield better performance than prompting off-the-shelf LLMs, but requires annotated training examples. A common approach to obtaining multilingual supervision is to translate existing, often manually annotated, English data into other languages. For extraction tasks, however, annotations are at the word or phrase level, requiring not only translating the text but also label projection \citep{lee-etal-2018-semi, pmlr-v119-hu20b, fei-etal-2020-cross, garcia-ferrero-etal-2023-projection, parekh-etal-2024-contextual, le2024constrained} onto the corresponding spans in the target language.
One effective and efficient method for label projection is to insert special markers around all labeled spans in the source sentence and then translate the marked sentence into the target languages \citep{chen-etal-2023-frustratingly, chen-etal-2025-translation,k-etal-2026-just}. Specifically, we use the HTML tag \texttt{<span class=`id'> </span>} to mark the labeled spans. The resulting multilingual data are combined with the original English data to form a unified training set. 

Formally, let $D_{en}$ be the English dataset and $D^l_{tr}$ be the translated dataset for each language $l \in L$, where $L$ denotes the set of target languages. Let $D_{tr} = \cup_{l \in L} D^l_{tr}$ denote the set of all translated data. The model is then fine-tuned as follows: 


\begin{equation}
\label{eq:translate-train}
    \pi^* =
\arg\min_{\pi}
\mathcal{L}(\pi; D_{en} \cup D_{tr}),
\end{equation}

\noindent where $\pi$ denotes the model and $\mathcal{L}$ is the loss function. We frame various extraction tasks within an instruction-tuning paradigm, where the model receives a task description, optional schema information, and an input text, and generates a structured output containing labeled spans, as illustrated in Figure \ref{fig:prompt_example_ner} in the Appendix.




\subsection{Selecting Training Data from Translations}

As the translated training set \(D_{tr}\) grows with the number of target languages, training on all translated instances becomes computationally expensive and may not yield further performance gains. A widely adopted approach is to filter out low-quality instances, such as those with incorrectly transferred labels identified using heuristics \citep{chen-etal-2023-frustratingly, ebing-glavas-2025-devil} and those with low translation quality scores according to reference-free MT metrics \citep{zhang-etal-2024-enhancing-multilingual}. However, quality-based filtering focuses on reliability rather than contribution to learning. In the next section, we consider  difficulty of instances, as well as a weighted combination of difficulty and quality to study this problem.




\begin{table*}[t]

    \centering
    \small
    \resizebox{0.97\linewidth}{!}{%
    {\renewcommand{\arraystretch}{1}
    
    \begin{tabular}{lllll}
        \toprule
        Dataset & Domain & Task & Languages & Usage \\
        \midrule
        NCBIDisease \citep{DOGAN20141} & Biomedical & NER & English & Train \\
        BC5CDR \citep{10.1093/database/baw068} & Biomedical & NER & English & Train \\
        MultiSpanQA \citep{li-etal-2022-multispanqa} & Wiki & QA & English & Train \\
        MASSIVE\textsubscript{En} \citep{fitzgerald-etal-2023-massive} & Spoken & Slot filling & English & Train \\
        RED\textsuperscript{FM}\textsubscript{En} \citep{huguet-cabot-etal-2023-red} & Wiki & Relation extraction & English & Train \\
        Few-NERD \citep{ding-etal-2021-nerd} & Wiki & Fine-grained NER & English & Train \\
        TBO \citep{zampieri-etal-2023-target} & Social & Targeted Offensive Detection & English & Train \\
        HateXplain \citep{mathew2021hatexplain} & Social & Hate speech explanation & English & Train \\
        PsiloQA \citep{rykov-etal-2025-models} & Wiki & Hallucination detection & English & Train \\
        \midrule
        E3C \citep{Magnini2021TheEP} & Biomedical & NER & 4 non-En & Eval. \\
        Naamapadam \citep{mhaske-etal-2023-naamapadam} & News & NER & 9 Indic & Eval. \\
        IndicQA \citep{doddapaneni-etal-2023-towards} & Wiki & QA & 11 Indic & Eval. \\
        MASSIVE \citep{fitzgerald-etal-2023-massive} & Spoken & Slot filling & 15 low-resource & Eval. \\
        RED\textsuperscript{FM} \citep{huguet-cabot-etal-2023-red} & Wiki & Relation extraction & 6 non-En & Eval. \\
        MultiCoNER-v2 \citep{fetahu-etal-2023-multiconer} & Wiki & Fine-grained NER & 11 non-En & Eval. \\
        Mu-SHROOM \citep{vazquez-etal-2025-semeval} & Wiki & Hallucination detection & 13 non-En & Eval. \\
        Hate Speech \\
        \quad ToxiCN \citep{bai-etal-2025-state} & Social & Toxic span extraction & Chinese & Eval. \\
        \quad KOLD \citep{jeong-etal-2022-kold} & Social & Offensive span extraction & Korean & Eval. \\
        \quad ViHOS \citep{hoang-etal-2023-vihos} & Social & Hateful/offensive span extraction & Vietnamese & Eval. \\
        \bottomrule
    \end{tabular}
    }}
    \caption{Datasets used in the instruction fine-tuning experiments.}
    \label{tab:dataset}
\end{table*}

\section{Selection Criteria for Translated Data}
\label{sec:metrics}

In this section, we introduce scoring functions for estimating the difficulty, quality, and joint quality-difficulty of translated training examples, along with the corresponding data selection strategies.

\paragraph{Data Difficulty Estimation} Translated training examples can differ in how much additional learning signal they provide even when they have similar quality. For instance, simple examples, such as extremely short phrases, are often easier to translate, resulting in high translation quality but limited learning value. We define the  scoring function for instance difficulty as below:
\begin{equation}
\label{eq:difficulty}
    \text{d}(\bar{x}_i, \bar{y}_i) = \mathcal{L}(\pi_{En}(\bar{x}_i), \bar{y}_i)
\end{equation}
where $(\bar{x}_i, \bar{y}_i)$ denotes a translated data point and its translated label, $\pi_{En}$ is the model fine-tuned on the full English dataset, and $\mathcal{L}$ is the task-specific loss. Intuitively, if the model fine-tuned on English data can already solve a translated example, the example is considered simple and may provide limited additional learning signal. Conversely, examples that result in high loss are considered difficult and may be more informative for learning.

\paragraph{Data Quality Estimation} To assess the data quality, we consider two dimensions: (1) translation quality and, importantly, (2) label transfer accuracy. Translation quality, which reflects how faithfully the target sentence conveys the meaning of the source sentence, can be measured with an established reference-free machine translation (MT) evaluation metric, such as XCOMET-XXL \citep{guerreiro-etal-2024-xcomet}. We measure label transfer accuracy based on the percentage of label spans that are correctly projected to the translated sentence and have precise boundaries. Specifically, we prompt Gemma-3-27B-IT \citep{team2025gemma} to judge whether the target label span is a correct translation of the source label span and whether the target span incorrectly includes any surrounding words. To assess its reliability, we evaluate the correlation between the metric and downstream performance in \S\ref{sec:correlation}, and observe a moderate-to-strong positive correlation in most settings. Prompts are included in Figure~\ref{fig:judge-prompt} in the Appendix. 

\paragraph{Joint Quality-Difficulty Scoring} Quality and difficulty can sometimes conflict with each other. For instance, a high-quality translation may be too simple to be useful for training, while a difficult example may be more prone to translation errors, as illustrated by example \circnum{1} in Figure \ref{fig:overview}. Additionally, extremely difficult examples may represent outliers  \citep{mindermann2022prioritized}. In \S \ref{subsec:difficulty_analyses}, across most tasks, the hardest examples tend to have no labels or fewer labels than the average number of labels per example in that task. We hypothesize that fine-tuning on high-quality translations that are not too extreme in terms of difficulty may yield better performance. To capture this intuition, we define a scoring function $S$ that combines translation quality with a difficulty-based weighting term:
\begin{equation}
    \label{eq:quality-difficulty}
        S(\bar{x}_i, \bar{y}_i) = q(\bar{x}_i, \bar{y}_i) \cdot
        \mathcal{N}(d(\bar{x}_i, \bar{y}_i); \tau, \sigma)
\end{equation}
where $q$ and $d$ denote the quality (XCOMET-XXL) and difficulty scores (Eq.~\ref{eq:difficulty}), respectively. In practice, we use the percentile ranks of $q$ and $d$ before computing S. $\mathcal{N}$ denotes a Gaussian weighting function centered at a target difficulty percentile $\tau$ with standard deviation $\sigma$. Importantly, the scoring function is fully deterministic and does not involve stochastic sampling. The Gaussian term is used only to smoothly prioritize examples whose difficulty is near the target percentile while softly reducing the weight of examples farther from the target difficulty. We set $\tau = 0.4$ and $\sigma = 0.7$. The choice of Gaussian weighting is further supported by additional experiments showing that scoring functions that simply favor more difficult examples, such as the product of quality and difficulty scores or the difficulty score alone, lead to substantially worse performance (see  
Appendix \ref{sec:app_selection_exp_details} for more details). 



\begin{figure*}[t]
    \centering
    \includegraphics[width=\linewidth]{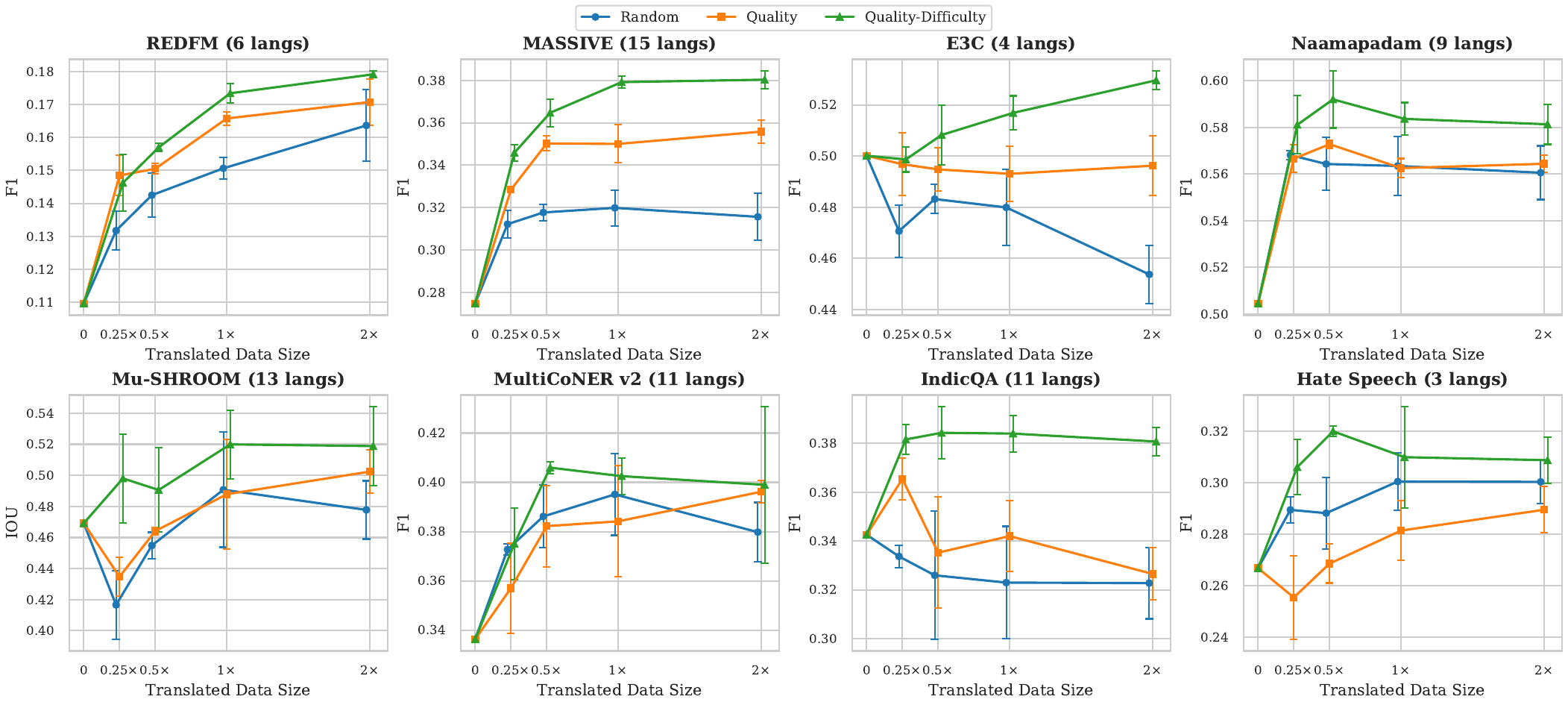}
    \caption{Performance of Gemma-3-4B-IT across benchmarks when fine-tuned on translated data selected using different strategies. The x-axis shows the amount of translated training data as a multiple ($\times$) of the fixed English training data size. For each benchmark, results are averaged over all non-English languages and three runs with different random seeds. Selecting data using both quality metrics and difficulty (\textbf{Quality-Difficulty}) achieves the best performance across most data ratios and benchmarks.}
    \label{fig:multitask-results}
\end{figure*}

\paragraph{Data Selection Strategies} 
In main experiments (\S \ref{sec:data-filtering}), we consider two strategies: \textbf{Quality}, which uses the XCOMET-XXL score, and \textbf{Quality-Difficulty}, which uses the combined score defined in Eq. \ref{eq:quality-difficulty}. Both strategies prioritize translated examples with perfect label transfer accuracy, then rank the remaining examples using their respective scoring functions.

\section{Experiments}
\label{sec:data-filtering}

In this section, we investigate which strategy is the most effective for selecting the translated data.

\subsection{Setup} 
\label{subsec:main_setup}
\paragraph{Data} Table \ref{tab:dataset} summarizes all the training and test datasets used in our experiments.  We evaluate on 8 multilingual test sets, covering diverse tasks and languages. We translate the English training data into 20 non-English languages for instruction fine-tuning experiments: Arabic, Chinese, German, French, Italian, Spanish, Portuguese, Persian, Czech, Russian, Bulgarian, Bengali, Gujarati, Hindi, Kannada, Malayalam, Marathi, Punjabi, Tamil, and Telugu, while the remaining evaluation languages are evaluated in a zero-shot cross-lingual setting. Specifically, we sample 10,000 training examples from nine English datasets and use Gemma-3-27B-IT to jointly translate the text and project the annotated labels using the mark-then-translate method \citep{chen-etal-2023-frustratingly}, as described in \S \ref{subsec:background}. Additional details, including the evaluation languages, the per-task breakdown of the English training data, and hyperparameters, are provided in Appendix \ref{sec:app_selection_exp_details}.




\paragraph{Fine-tuning on Selected Data} We fine-tune Gemma-3-4B-IT using QLoRA \citep{NEURIPS2023_1feb8787}. The training data consist of the full English training set and a subset of the translated data. We vary the size of the translated subset using four ratios: 0.25, 0.5, 1, and 2. These ratios indicate the amount of translated data selected relative to the size of the English training set. For example, given that the English training set contains 10,000 examples, a ratio of 0.5 corresponds to selecting 5,000 translated examples. Selection is performed independently for each task-language pair, ensuring an even allocation of translated examples across pairs. In addition to \textbf{Quality} and \textbf{Quality-Difficulty} (Eq. \ref{eq:quality-difficulty}), we also include \textbf{Random}, which selects translated examples randomly.

\begin{figure}[t]
    \centering
    \includegraphics[width=\linewidth]{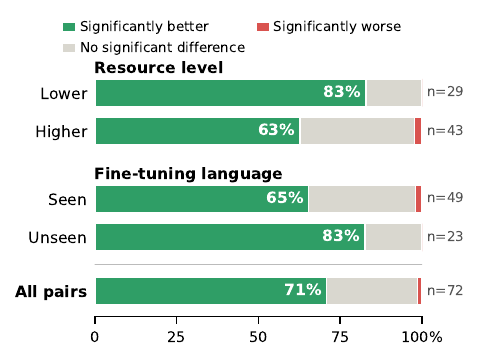}
    \caption{Percentage of task–language pairs in which Quality-Difficulty performs significantly better, significantly worse, or not significantly differently from Quality at the 1$\times$ ratio. The task-language pairs are grouped by (1) language resource level (lower- or higher-resource) and (2) whether the language is seen during fine-tuning (i.e., has translated training data) or unseen. Statistical significance is determined using paired bootstrap tests ($p < 0.05$). n: number of pairs.}
    \label{fig:winrate}
\end{figure}

\begin{figure*}[t]
    \centering
    \includegraphics[width=\linewidth]{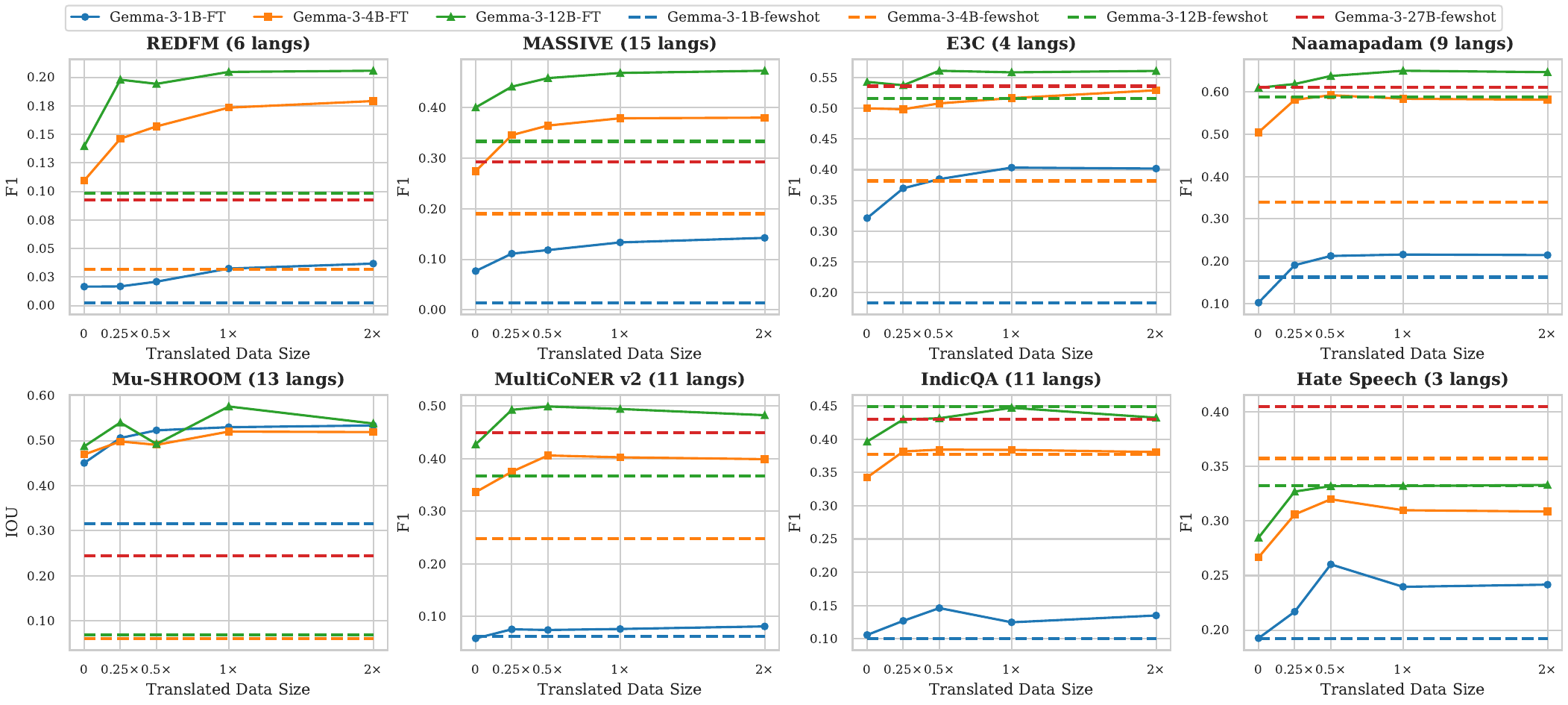}
    \caption{Few-shot prompting and fine-tuning performance of Gemma-3 models of different sizes across benchmarks. Fine-tuned models (-FT) are trained on English data plus translated data selected by Quality-Difficulty. The x-axis shows the translated data size as a multiple ($\times$) of the English training data size, with the English data size held constant. For each benchmark, results are averaged across all non-English languages. Fine-tuning outperforms few-shot prompting on most benchmarks, with Hate Speech and IndicQA being the two exceptions.}
    \label{fig:modelsize-results}
    \vspace{-0.5cm}
\end{figure*}

\begin{figure*}[t]
    \centering
    \includegraphics[width=0.98\linewidth]{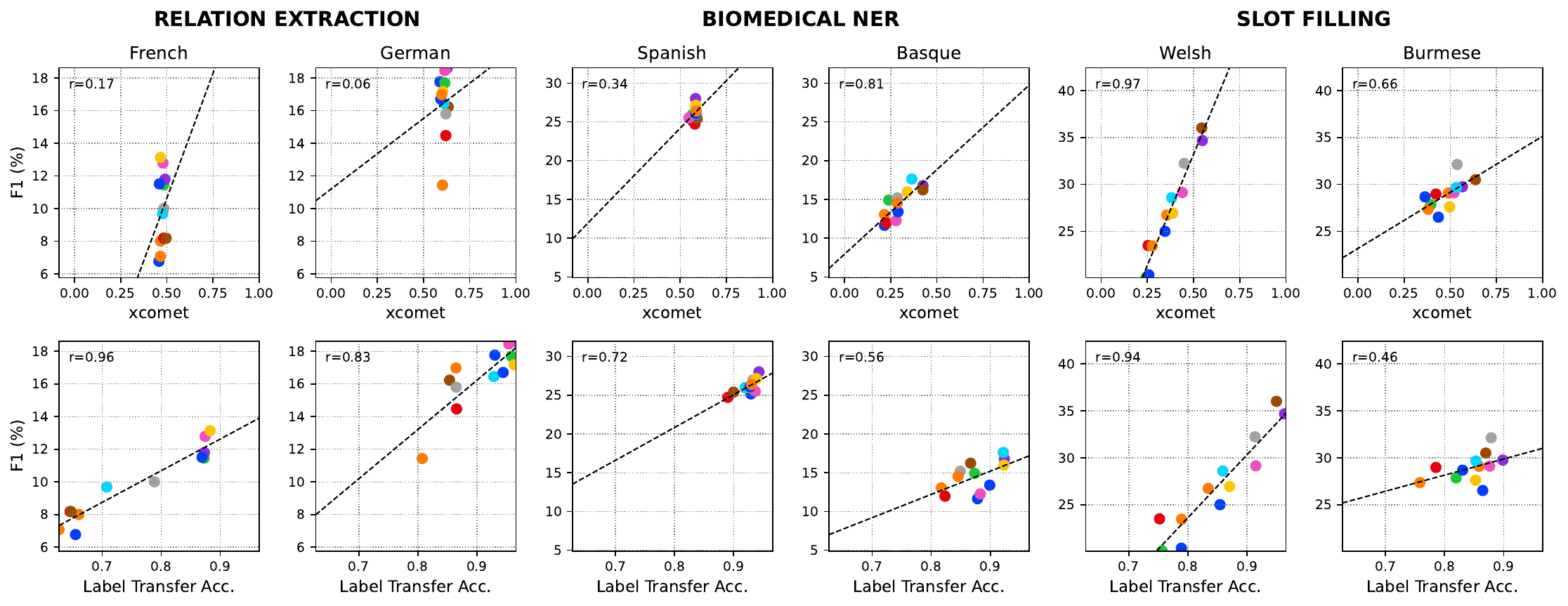}
    \caption{Pearson \textit{r} correlations between model performance and XCOMET - translation quality (\textbf{Top}) or label transfer accuracy (\textbf{Bottom}). Each color indicates a different pipeline used to translate English training data. After translation, models are fine-tuned on the translated data; performance is shown on the y-axis.  Translation quality has low or moderate correlation with performance in French, German (Relation Extraction) and Spanish (Biomedical NER), whereas label transfer accuracy shows a substantially stronger correlation in these settings. This difference arises because, in these settings, XCOMET scores are similar across translation datasets, while label transfer accuracy varies substantially. Correlations for additional task-language pairs are shown in Table \ref{tab:single_task}.}
    \label{fig:quality_correlation}
\end{figure*}

\subsection{Results}

\paragraph{Overall Performance and Data Efficiency} Figure~\ref{fig:multitask-results} compares the performance of fine-tuned Gemma-3-4B-IT under different data selection strategies. Across all 8 evaluation datasets, the Quality-Difficulty method outperforms the other two selection methods at nearly every translated data ratio. It also achieves the highest peak performance on all datasets. Moreover, Quality-Difficulty is more data-efficient. In particular, on 6 of the 8 datasets, Quality-Difficulty at 0.5$\times$  outperforms both Quality and Random methods at their respective best-performing data sizes. In the comparison between Random and Quality, a notable trend is that Random selection consistently outperforms Quality selection on Hate Speech across all data sizes. A possible explanation is that the English Hate Speech datasets are derived from social media and contain noisy, informal, and often ungrammatical text. Such characteristics make it difficult to assess translated data quality reliably using automatic MT metrics.

We also investigate whether the advantage of Quality-Difficulty over Quality selection criteria also holds with another model. We repeat the experiments using Llama-3.2-3B-Instruct and observe a similar result. Quality-Difficulty outperforms Quality on 7 of the 8 datasets and performs comparably on the remaining one (details in Appendix~\ref{sec:app_additional_results}).


\paragraph{Significance Analysis}
We take a closer look at the advantage of Quality-Difficulty over Quality at the 1$\times$ setting, where translated and English data are of equal size. We examine how consistently it holds across individual task-language pairs and different language groups. Across the 8 multilingual test sets, there are 72 task-language pairs in total. Quality-Difficulty outperforms Quality in 68 of these 72 pairs, averaged over three runs with random seeds. A paired bootstrap test \citep{koehn-2004-statistical} further shows that the improvement is statistically significant in 51 of these pairs ($p < 0.05$). Figure~\ref{fig:winrate} shows the percentage of task-language pairs in which Quality-Difficulty significantly outperforms Quality, with pairs grouped by two criteria: by language resource level (higher or lower resource languages) and by whether the language is included in the translated training data (seen) or not (unseen). Quality-Difficulty significantly outperforms Quality in most pairs in every group. This advantage is more pronounced for lower-resource and unseen languages, with significant improvements observed in 83\% of pairs in both groups.



\subsection{Comparison with Few-Shot Prompting}

Recent instruction-tuned LLMs already exhibit strong multilingual capabilities and can perform multilingual tasks effectively with only a few demonstrations \citep{team2025gemma, yang2025qwen3}. Here, we investigate whether fine-tuning on translated data provides additional benefits over few-shot prompting across different model sizes. Following the same training and evaluation setup described in \S \ref{subsec:main_setup}, we fine-tune Gemma-3 models at three scales (1B, 4B, and 12B). We use Quality-Difficulty to select the translated training data, as it yields the best performance for Gemma-3-4B.

Figure \ref{fig:modelsize-results} compares the performance of the original Gemma-3-IT models under few-shot prompting (with three English demonstrations) with that of the same models after fine-tuning on translated data. Overall, fine-tuning improves performance over few-shot prompting on most datasets across all model sizes. Notably, the fine-tuned 12B model even outperforms the few-shot 27B model on 7 of the 8 datasets. Fine-tuning also benefits Gemma-3-27B. Due to its high computational cost, we fine-tune this model only at the 1$\times$ ratio and report the comparison with few-shot prompting in Table \ref{tab:gemma3-27b}. The fine-tuned model achieves an average score of 47.5\% across the eight datasets, compared with 38.3\% under few-shot prompting. That said, fine-tuning does not consistently outperform few-shot prompting across all datasets. For the 4B and 12B models, fine-tuning yields worse performance or little to no improvement on Hate Speech and IndicQA. For IndicQA, a likely reason is that question answering is a common task on which recent LLMs are already extensively trained, leaving little room for improvement from additional fine-tuning. For Hate Speech, fine-tuning on translated data benefits only the smaller model (1B), while it brings no improvement or decreases performance for larger models. This may be due to cultural specificity: many hate speech expressions cannot be translated literally or may lose their intensity after translation.

Figure \ref{fig:modelsize-results} also shows how much translated data is needed to improve multilingual performance. For the 4B and 12B models, competitive performance is typically reached at ratios of 0.5 or 1.0. Beyond these points, performance improves only slightly or degrades, indicating that a small amount of translated data is needed for effective fine-tuning.

\section{Analyses}
\label{sec:correlation}
In this section, we analyze the two signals underlying our selection strategy: we assess how each component of data quality relates to downstream performance (\S \ref{subsec:quality_analysis}), and examine what the difficulty score captures (\S \ref{subsec:difficulty_analyses}).

\subsection{Assessing Individual Data Quality Dimensions}
\label{subsec:quality_analysis}

In \S \ref{sec:data-filtering}, we estimate the data quality by combining a reference-free MT metric (XCOMET-XXL) with label transfer accuracy. Here, we investigate whether the MT metric alone is sufficient to assess data quality or whether label-aware signals provide complementary information. To this end, we evaluate the correlation between each metric and downstream performance in a controlled single-task, single-language setting, where a model is fine-tuned on translated training data for one task in one non-English language. This setting minimizes confounding factors from multilingual multitask training, such as task and language interference. 



\paragraph{Tasks and datasets} We consider the following tasks and datasets: Relation Extraction (RED\textsuperscript{FM} \citep{huguet-cabot-etal-2023-red}), Biomedical NER (E3C \citep{Magnini2021TheEP}) and Slot Filling (MASSIVE \citep{fitzgerald-etal-2023-massive}), spanning 12 target languages. Details about the selected language per dataset are in Table \ref{tab:single_task}. We evaluate each task on the test split of the corresponding dataset using F1.


\paragraph{Experimental setup} For each task-language pair, we construct 12 translated datasets using different MT models and label projection methods (see Appendix \ref{sec:correlation-app}). We combine each translated dataset with the original English training data to form a training dataset. We fine-tune Gemma-3-270M-IT on each dataset and evaluate the predictive power of XCOMET-XXL, label transfer accuracy, and two additional reference-free MT metrics, MetricX-24 \citep{juraska-etal-2024-metricx}, and GEMBA-ESA \citep{zouhar2024ai}. To evaluate the predictive power of a metric for each task-language pair, we first compute an overall score for each of the 12 training datasets. Specifically, we average the metric scores across all translated examples in each dataset. We then compute the Pearson correlation coefficient ($r$) between these overall scores and the corresponding performance of the 12 fine-tuned models. We use Gemma-3-27B-IT as the judge for both GEMBA-ESA and the label transfer accuracy.

\begin{table}[t]
    \centering
    \small 
    \resizebox{0.97\linewidth}{!}{%
    {\renewcommand{\arraystretch}{1}
    \begin{tabular}{llcccc}
    \toprule
    \textbf{Tasks} & \textbf{Benchmark} 
        & \multicolumn{4}{c}{\textbf{Data Quality Metric}} \\
        \cmidrule(lr){3-6}
        & & MetricX & XCOMET & GEMBA-ESA & LT Acc. \\
         \midrule
         \multirow{8}{*}{\rotatebox{90}{\parbox{1.7cm}{\centering Relation Extraction}}} 
         & RED\textsuperscript{FM} & & & & \\
         \cmidrule(lr){2-2}
         & Arabic  & 0.11 & 0.09 & 0.10 & 0.57\\
         & German  & 0.11 & 0.06 & 0.12 & 0.83* \\
         & Spanish & 0.31 & 0.35 & 0.16 & 0.68* \\
         & French  & 0.12 & 0.17 & 0.14 & 0.96*\\
         & Italian & 0.02 & -0.04 & -0.05 & 0.70* \\
         & Chinese & 0.19 & 0.07 & 0.02 & 0.33 \\
         \cmidrule(lr){2-6}
         & Overall & 0.14 & 0.12 & 0.08 & 0.75 \\
         \midrule
        \multirow{5}{*}{\rotatebox{90}{\parbox{1.7cm}{\centering Biomedical NER}}}
         & E3C \\
         \cmidrule(lr){2-2}
         & Spanish & 0.48 & 0.34 & 0.54 & 0.72* \\
         & French  &  0.22 & 0.04 &  0.36 &  0.98* \\
         & Italian & 0.29 &  0.09 &  0.44 &  0.74* \\
         & Basque  & 0.81* & 0.81* & 0.82* &  0.56 \\
         \cmidrule(lr){2-6}
         & Overall & 0.50 & 0.38 & 0.57 & 0.82 \\
         \midrule
        \multirow{7}{*}{\rotatebox{90}{Slot Filling}} 
         & MASSIVE & & & & \\
         \cmidrule(lr){2-2}
         & Armenian & 0.84* & 0.87* & 0.81* & 0.79* \\
         & Khmer    &  0.70* & 0.70*  & 0.66*  & 0.61* \\
         & Burmese  &  0.62* & 0.66*  & 0.59*  & 0.46 \\
         & Kannada  & 0.62* & 0.61* & 0.56 & 0.75* \\
         & Welsh    & 0.97* & 0.97* & 0.97* & 0.94* \\
         \cmidrule(lr){2-6}
         & Overall  & 0.81 & 0.83 & 0.79 & 0.76 \\
    \bottomrule
    \end{tabular}
    }}
    \caption{Pearson correlation (r) between data quality metrics and downstream performance (LT Acc.: Label transfer accuracy), computed over 12 data points per task-language pair. ``*'': statistical significance ($p < 0.05$). ``Overall'': Fisher-z average of per-language correlations. In Relation Extraction and Biomedical NER, translation quality metrics (MetricX, XCOMET, GEMBA-ESA) show low or moderate correlations in several languages, where translated datasets have similarly high translation quality but large differences in label transfer accuracy (see Fig \ref{fig:quality_correlation}).}
    \label{tab:single_task}
\end{table}

\paragraph{Finding \#1: MT metrics fail when label span errors dominate.} 

In Relation Extraction and Biomedical NER, MT metrics generally show weak or moderate correlations with downstream performance, whereas label transfer accuracy correlates strongly in most languages (Table \ref{tab:single_task}). This occurs because the overall translation quality is similarly high across translated datasets, leaving limited variation for MT metrics to distinguish, while label transfer errors vary substantially  (e.g., French column of Figure \ref{fig:quality_correlation}). Manual analysis of French examples reveals a common error: function words are incorrectly included at the beginning of entity spans, as in ``\textcolor{red}{le} 4 décembre 2019'', and ``\textcolor{red}{l'}Université Pompeu Fabra''. These errors arise from differences in annotation conventions rather than incorrect semantic alignment, making them difficult for MT metrics to capture.

\paragraph{Finding \#2: MT metrics succeed when translation errors dominate.} In Slot Filling, MT metrics significantly correlate with downstream performance across all languages except for GEMBA-ESA on Kannada, and slightly outperform label transfer accuracy overall. A similar pattern holds for Basque in Biomedical NER, where all three MT metrics reach correlations above 0.8. This may be attributed to lower translation quality in these languages. Poor translations can introduce errors both within label spans, through mistranslation or omission, and in the surrounding context, degrading the overall training signal. By capturing this sentence-level degradation, MT metrics provide a strong signal of downstream performance.

\begin{figure}[t]
    \centering
    \includegraphics[width=\linewidth]{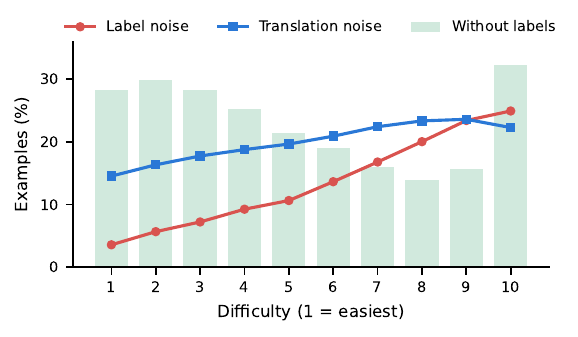}
    \caption{Percentage of examples with label noise, with translation noise and without labels within each difficulty level, averaged over all task–language pairs. Noise becomes more common as difficulty increases, while examples without labels are most frequent at both ends.}
    \label{fig:difficulty_noise}
\end{figure}

\subsection{Understanding What Difficulty Captures}
\label{subsec:difficulty_analyses}
We next investigate what the difficulty score captures and how it relates to the characteristics of the translated examples.

\paragraph{High difficulty can signal noise} 

For each task-language pair, we rank translated examples by difficulty and partition them into ten equal-sized bins. Within each bin, we calculate the percentage of examples exhibiting each type of noise: label noise (imperfect label transfer accuracy) and translation noise (XCOMET scores in the bottom 20\% within the corresponding task-language pair). We then average these percentages across all task–language pairs. Figure \ref{fig:difficulty_noise} shows that both types of noise become more common as difficulty increases, consistent with our hypothesis that highly difficult examples may be noisier.

\paragraph{Examples without labels are concentrated at both ends} Using the same difficulty bins, we calculate the proportion of examples without labels in each bin. Figure \ref{fig:difficulty_noise} shows that these examples are concentrated at both ends of the difficulty spectrum. For easy examples without labels, the English-only model already predicts the empty output correctly, providing little additional learning signal. In contrast, hard examples without labels receive high difficulty scores because difficulty is measured as the mean loss per output token. Since the empty output consists of only a few tokens, an incorrect prediction results in a high average loss. This partly explains why selection methods that favor more difficult examples substantially underperform Quality-Difficulty: they tend to over-select translated examples without labels in certain tasks. Specifically, selecting data solely based on difficulty or linearly weighting quality by difficulty reduces the average score across the 8 test datasets by more than 30\% relative to Quality-Difficulty (Appendix \ref{sec:app_additional_results}).

Furthermore, among examples with at least one label, moderately difficult examples have an average number of labels per example closest to that of the English training data in 7 of the 9 tasks. Examples at both ends of the difficulty spectrum tend to have fewer labels. These observations provide a partial explanation for why Quality-Difficulty benefits from targeting moderately difficult examples.

\section{Related work}

\paragraph{Translation-based Data Augmentation for Extraction Tasks}

Cross-lingual transfer for extraction tasks often relies on machine translation with label projection, which maps source spans to translated text. Prior work has explored several label projection strategies, including word-alignment-based projection \citep{fei-etal-2020-cross, ebing-glavas-2025-devil}, MT-based approaches that jointly translate sentences and project labels \citep{lee-etal-2018-semi, pmlr-v119-hu20b, chen-etal-2023-frustratingly, le2024constrained}, dedicated span projection models \citep{garcia-ferrero-etal-2023-projection}, and, more recently, LLM prompting \citep{parekh-etal-2024-contextual, zuo-etal-2025-knowcoder}.

\paragraph{Selection of Translated Training Data} 

In extraction tasks, a common practice is to discard translated instances with failed label projections \citep{garcia-ferrero-etal-2023-projection, parekh-etal-2024-contextual}, alongside rule-based heuristics \citep{chen-etal-2023-frustratingly, le2024constrained, ebing-glavas-2025-devil}. \citet{zuo-etal-2025-knowcoder} instead refine translated sentences and projected spans through rephrasing to improve translation and label quality. While reference-free MT metrics are widely used to filter noisy parallel corpora \citep{peter-etal-2023-theres}, their effectiveness for translated data with span-level labels remains unclear. In this work, we assess translated data quality using both reference-free MT metrics and LLM-judged label transfer accuracy, and show that the latter captures label errors that MT metrics miss. More related work is discussed in Appendix \ref{sec:additional-related}.

\section{Conclusion}

In this work, we study how to select translated data for multilingual extraction tasks. We show that reference-free MT metrics often miss translation-induced label errors, while label transfer accuracy provides a complementary quality signal. Prioritizing translated data by both translation quality and label transfer accuracy generally improves performance over random selection, and additionally accounting for example difficulty leads to further gains. We also find that, for Gemma-3-IT 4B and 12B models, using translated data at 0.5$\times$ or 1$\times$ the size of the English data achieves competitive or even superior performance compared to training with larger translated datasets. Finally, even for LLMs with strong multilingual abilities, fine-tuning on translated data remains useful, outperforming few-shot prompting on 6 of 8 datasets.


\section*{Limitations}

In the data selection experiment setup, we vary the mixing ratio between the English and translated data while keeping the amount of translated data fixed across target languages. Adjusting the allocation for individual languages may further improve performance. A promising direction for future work is to investigate how to select the target languages for translation and how to determine the optimal language mixing ratio. Due to cost constraints, we only experiment with an open-source model in the LLM-as-a-judge setup. Our analysis of the correlation between this metric and model performance shows that Gemma-3-27B-IT works reasonably well; however, leveraging proprietary models such as GPT-6 or Gemini-3 may yield more accurate judgments.

\section*{Acknowledgments}
This research is supported in part by the NSF under grant numbers IIS-2144493, IIS-2052498,
SMA-2418946, and NAIRR250217, in addition to a gift from Google.  Any opinions, findings, and
conclusions or recommendations expressed in this material are those of the author(s) and do not
necessarily reflect the views of the National Science Foundation.

\bibliography{custom}

@inproceedings{chang-etal-2024-multilinguality,
    title = "When Is Multilinguality a Curse? Language Modeling for 250 High- and Low-Resource Languages",
    author = "Chang, Tyler A.  and
      Arnett, Catherine  and
      Tu, Zhuowen  and
      Bergen, Benjamin K.",
    editor = "Al-Onaizan, Yaser  and
      Bansal, Mohit  and
      Chen, Yun-Nung",
    booktitle = "Proceedings of the 2024 Conference on Empirical Methods in Natural Language Processing",
    month = nov,
    year = "2024",
    address = "Miami, Florida, USA",
    publisher = "Association for Computational Linguistics",
    url = "https://aclanthology.org/2024.emnlp-main.236/",
    doi = "10.18653/v1/2024.emnlp-main.236",
    pages = "4074--4096",
}

@inproceedings{wang-etal-2022-maven,
    title = "{MAVEN}-{ERE}: A Unified Large-scale Dataset for Event Coreference, Temporal, Causal, and Subevent Relation Extraction",
    author = "Wang, Xiaozhi  and
      Chen, Yulin  and
      Ding, Ning  and
      Peng, Hao  and
      Wang, Zimu  and
      Lin, Yankai  and
      Han, Xu  and
      Hou, Lei  and
      Li, Juanzi  and
      Liu, Zhiyuan  and
      Li, Peng  and
      Zhou, Jie",
    editor = "Goldberg, Yoav  and
      Kozareva, Zornitsa  and
      Zhang, Yue",
    booktitle = "Proceedings of the 2022 Conference on Empirical Methods in Natural Language Processing",
    month = dec,
    year = "2022",
    address = "Abu Dhabi, United Arab Emirates",
    publisher = "Association for Computational Linguistics",
    url = "https://aclanthology.org/2022.emnlp-main.60/",
    doi = "10.18653/v1/2022.emnlp-main.60",
    pages = "926--941",
}

@inproceedings{tan-etal-2023-recess,
    title = "{RECESS}: Resource for Extracting Cause, Effect, and Signal Spans",
    author = {Tan, Fiona Anting  and
      Hettiarachchi, Hansi  and
      H{\"u}rriyeto{\u{g}}lu, Ali  and
      Oostdijk, Nelleke  and
      Caselli, Tommaso  and
      Nomoto, Tadashi  and
      Uca, Onur  and
      Liza, Farhana Ferdousi  and
      Ng, See-Kiong},
    editor = "Park, Jong C.  and
      Arase, Yuki  and
      Hu, Baotian  and
      Lu, Wei  and
      Wijaya, Derry  and
      Purwarianti, Ayu  and
      Krisnadhi, Adila Alfa",
    booktitle = "Proceedings of the 13th International Joint Conference on Natural Language Processing and the 3rd Conference of the Asia-Pacific Chapter of the Association for Computational Linguistics (Volume 1: Long Papers)",
    month = nov,
    year = "2023",
    address = "Nusa Dua, Bali",
    publisher = "Association for Computational Linguistics",
    url = "https://aclanthology.org/2023.ijcnlp-main.6/",
    doi = "10.18653/v1/2023.ijcnlp-main.6",
    pages = "66--82"
}

@inproceedings{yang-etal-2020-semeval,
    title = "{S}em{E}val-2020 Task 5: Counterfactual Recognition",
    author = "Yang, Xiaoyu  and
      Obadinma, Stephen  and
      Zhao, Huasha  and
      Zhang, Qiong  and
      Matwin, Stan  and
      Zhu, Xiaodan",
    editor = "Herbelot, Aurelie  and
      Zhu, Xiaodan  and
      Palmer, Alexis  and
      Schneider, Nathan  and
      May, Jonathan  and
      Shutova, Ekaterina",
    booktitle = "Proceedings of the Fourteenth Workshop on Semantic Evaluation",
    month = dec,
    year = "2020",
    address = "Barcelona (online)",
    publisher = "International Committee for Computational Linguistics",
    url = "https://aclanthology.org/2020.semeval-1.40/",
    doi = "10.18653/v1/2020.semeval-1.40",
    pages = "322--335",
}

@inproceedings{pavlopoulos-etal-2022-acl,
    title = "From the Detection of Toxic Spans in Online Discussions to the Analysis of Toxic-to-Civil Transfer",
    author = "Pavlopoulos, John  and Laugier, L{\'e}o and Xenos, Alexandros and Sorensen, Jeffrey and Androutsopoulos, Ion",
    booktitle = "Proceedings of the 60th Annual Meeting of the Association for Computational Linguistics (ACL 2022).",
    month = may,
    year = "2022",
    address = "Dublin, Ireland",
    publisher = "Association for Computational Linguistics",
}

@inproceedings{zampieri-etal-2023-target,
    title = "Target-Based Offensive Language Identification",
    author = "Zampieri, Marcos  and
      Morgan, Skye  and
      North, Kai  and
      Ranasinghe, Tharindu  and
      Simmmons, Austin  and
      Khandelwal, Paridhi  and
      Rosenthal, Sara  and
      Nakov, Preslav",
    editor = "Rogers, Anna  and
      Boyd-Graber, Jordan  and
      Okazaki, Naoaki",
    booktitle = "Proceedings of the 61st Annual Meeting of the Association for Computational Linguistics (Volume 2: Short Papers)",
    month = jul,
    year = "2023",
    address = "Toronto, Canada",
    publisher = "Association for Computational Linguistics",
    url = "https://aclanthology.org/2023.acl-short.66/",
    doi = "10.18653/v1/2023.acl-short.66",
    pages = "762--770",
}

@inproceedings{dou-etal-2024-reducing,
    title = "Reducing Privacy Risks in Online Self-Disclosures with Language Models",
    author = "Dou, Yao  and
      Krsek, Isadora  and
      Naous, Tarek  and
      Kabra, Anubha  and
      Das, Sauvik  and
      Ritter, Alan  and
      Xu, Wei",
    editor = "Ku, Lun-Wei  and
      Martins, Andre  and
      Srikumar, Vivek",
    booktitle = "Proceedings of the 62nd Annual Meeting of the Association for Computational Linguistics (Volume 1: Long Papers)",
    month = aug,
    year = "2024",
    address = "Bangkok, Thailand",
    publisher = "Association for Computational Linguistics",
    url = "https://aclanthology.org/2024.acl-long.741/",
    doi = "10.18653/v1/2024.acl-long.741",
    pages = "13732--13754",
}

@inproceedings{mathew2021hatexplain,
  title={Hatexplain: A benchmark dataset for explainable hate speech detection},
  author={Mathew, Binny and Saha, Punyajoy and Yimam, Seid Muhie and Biemann, Chris and Goyal, Pawan and Mukherjee, Animesh},
  booktitle={Proceedings of the AAAI conference on artificial intelligence},
  volume={35},
  number={17},
  pages={14867--14875},
  year={2021}
}

@article{wu2023fine,
  title={Fine-grained human feedback gives better rewards for language model training},
  author={Wu, Zeqiu and Hu, Yushi and Shi, Weijia and Dziri, Nouha and Suhr, Alane and Ammanabrolu, Prithviraj and Smith, Noah A and Ostendorf, Mari and Hajishirzi, Hannaneh},
  journal={Advances in Neural Information Processing Systems},
  volume={36},
  pages={59008--59033},
  year={2023}
}

@inproceedings{liu-etal-2022-token,
    title = "A Token-level Reference-free Hallucination Detection Benchmark for Free-form Text Generation",
    author = "Liu, Tianyu  and
      Zhang, Yizhe  and
      Brockett, Chris  and
      Mao, Yi  and
      Sui, Zhifang  and
      Chen, Weizhu  and
      Dolan, Bill",
    editor = "Muresan, Smaranda  and
      Nakov, Preslav  and
      Villavicencio, Aline",
    booktitle = "Proceedings of the 60th Annual Meeting of the Association for Computational Linguistics (Volume 1: Long Papers)",
    month = may,
    year = "2022",
    address = "Dublin, Ireland",
    publisher = "Association for Computational Linguistics",
    url = "https://aclanthology.org/2022.acl-long.464/",
    doi = "10.18653/v1/2022.acl-long.464",
    pages = "6723--6737",
}

@inproceedings{zhong-etal-2021-wikibias-detecting,
    title = "{WIKIBIAS}: Detecting Multi-Span Subjective Biases in Language",
    author = "Zhong, Yang  and
      Yang, Jingfeng  and
      Xu, Wei  and
      Yang, Diyi",
    booktitle = "Findings of the Association for Computational Linguistics: EMNLP 2021",
    month = nov,
    year = "2021",
    address = "Punta Cana, Dominican Republic",
    publisher = "Association for Computational Linguistics",
    url = "https://aclanthology.org/2021.findings-emnlp.155",
    pages = "1799--1814",
}

@inproceedings{Gunjal2023DetectingAP,
  title={Detecting and Preventing Hallucinations in Large Vision Language Models},
  author={Anisha Gunjal and Jihan Yin and Erhan Bas},
  booktitle={AAAI Conference on Artificial Intelligence},
  year={2023},
  url={https://api.semanticscholar.org/CorpusID:260887222}
}

@inproceedings{goel2023you,
  title={Who are you referring to? Coreference resolution in image narrations},
  author={Goel, Arushi and Fernando, Basura and Keller, Frank and Bilen, Hakan},
  booktitle={Proceedings of the IEEE/CVF International Conference on Computer Vision},
  pages={15247--15258},
  year={2023}
}

@inproceedings{li-etal-2020-cross,
    title = "Cross-media Structured Common Space for Multimedia Event Extraction",
    author = "Li, Manling  and
      Zareian, Alireza  and
      Zeng, Qi  and
      Whitehead, Spencer  and
      Lu, Di  and
      Ji, Heng  and
      Chang, Shih-Fu",
    editor = "Jurafsky, Dan  and
      Chai, Joyce  and
      Schluter, Natalie  and
      Tetreault, Joel",
    booktitle = "Proceedings of the 58th Annual Meeting of the Association for Computational Linguistics",
    month = jul,
    year = "2020",
    address = "Online",
    publisher = "Association for Computational Linguistics",
    url = "https://aclanthology.org/2020.acl-main.230/",
    doi = "10.18653/v1/2020.acl-main.230",
    pages = "2557--2568",
}

@inproceedings{rasheed2024glamm,
  title={Glamm: Pixel grounding large multimodal model},
  author={Rasheed, Hanoona and Maaz, Muhammad and Shaji, Sahal and Shaker, Abdelrahman and Khan, Salman and Cholakkal, Hisham and Anwer, Rao M and Xing, Eric and Yang, Ming-Hsuan and Khan, Fahad S},
  booktitle={Proceedings of the IEEE/CVF Conference on Computer Vision and Pattern Recognition},
  pages={13009--13018},
  year={2024}
}

@inproceedings{supernaturalinstructions,
  title={Super-NaturalInstructions:Generalization via Declarative Instructions on 1600+ Tasks},
  author={Wang, Yizhong and Mishra, Swaroop and Alipoormolabashi, Pegah and Kordi, Yeganeh and Mirzaei, Amirreza and Arunkumar, Anjana and Ashok, Arjun and Dhanasekaran, Arut Selvan and Naik, Atharva and Stap, David and others},
  booktitle={EMNLP},
  year={2022}
}

@inproceedings{zhang-etal-2024-scier,
    title = "{S}ci{ER}: An Entity and Relation Extraction Dataset for Datasets, Methods, and Tasks in Scientific Documents",
    author = "Zhang, Qi  and
      Chen, Zhijia  and
      Pan, Huitong  and
      Caragea, Cornelia  and
      Latecki, Longin Jan  and
      Dragut, Eduard",
    editor = "Al-Onaizan, Yaser  and
      Bansal, Mohit  and
      Chen, Yun-Nung",
    booktitle = "Proceedings of the 2024 Conference on Empirical Methods in Natural Language Processing",
    month = nov,
    year = "2024",
    address = "Miami, Florida, USA",
    publisher = "Association for Computational Linguistics",
    url = "https://aclanthology.org/2024.emnlp-main.726/",
    doi = "10.18653/v1/2024.emnlp-main.726",
    pages = "13083--13100",
}

@inproceedings{bai-etal-2021-pre,
    title = "Pre-train or Annotate? Domain Adaptation with a Constrained Budget",
    author = "Bai, Fan  and
      Ritter, Alan  and
      Xu, Wei",
    editor = "Moens, Marie-Francine  and
      Huang, Xuanjing  and
      Specia, Lucia  and
      Yih, Scott Wen-tau",
    booktitle = "Proceedings of the 2021 Conference on Empirical Methods in Natural Language Processing",
    month = nov,
    year = "2021",
    address = "Online and Punta Cana, Dominican Republic",
    publisher = "Association for Computational Linguistics",
    url = "https://aclanthology.org/2021.emnlp-main.409/",
    doi = "10.18653/v1/2021.emnlp-main.409",
    pages = "5002--5015",
}

@inproceedings{doneva-etal-2024-neurotrialner,
    title = "{N}euro{T}rial{NER}: An Annotated Corpus for Neurological Diseases and Therapies in Clinical Trial Registries",
    author = "Doneva, Simona Emilova  and
      Ellendorff, Tilia  and
      Sick, Beate  and
      Goldman, Jean-Philippe  and
      Cannon, Amelia Elaine  and
      Schneider, Gerold  and
      Ineichen, Benjamin Victor",
    editor = "Al-Onaizan, Yaser  and
      Bansal, Mohit  and
      Chen, Yun-Nung",
    booktitle = "Proceedings of the 2024 Conference on Empirical Methods in Natural Language Processing",
    month = nov,
    year = "2024",
    address = "Miami, Florida, USA",
    publisher = "Association for Computational Linguistics",
    url = "https://aclanthology.org/2024.emnlp-main.1050/",
    doi = "10.18653/v1/2024.emnlp-main.1050",
    pages = "18868--18890",
}

@inproceedings{nye2018corpus,
  title={A corpus with multi-level annotations of patients, interventions and outcomes to support language processing for medical literature},
  author={Nye, Benjamin and Li, Junyi Jessy and Patel, Roma and Yang, Yinfei and Marshall, Iain J and Nenkova, Ani and Wallace, Byron C},
  booktitle={Proceedings of the conference. Association for Computational Linguistics. Meeting},
  volume={2018},
  pages={197},
  year={2018}
}

@inproceedings{agrawal-etal-2022-large,
    title = "Large language models are few-shot clinical information extractors",
    author = "Agrawal, Monica  and
      Hegselmann, Stefan  and
      Lang, Hunter  and
      Kim, Yoon  and
      Sontag, David",
    editor = "Goldberg, Yoav  and
      Kozareva, Zornitsa  and
      Zhang, Yue",
    booktitle = "Proceedings of the 2022 Conference on Empirical Methods in Natural Language Processing",
    month = dec,
    year = "2022",
    address = "Abu Dhabi, United Arab Emirates",
    publisher = "Association for Computational Linguistics",
    url = "https://aclanthology.org/2022.emnlp-main.130/",
    doi = "10.18653/v1/2022.emnlp-main.130",
    pages = "1998--2022",
}

@article{moon2014sense,
  title={A sense inventory for clinical abbreviations and acronyms created using clinical notes and medical dictionary resources},
  author={Moon, Sungrim and Pakhomov, Serguei and Liu, Nathan and Ryan, James O and Melton, Genevieve B},
  journal={Journal of the American Medical Informatics Association},
  volume={21},
  number={2},
  pages={299--307},
  year={2014},
  publisher={BMJ Publishing Group BMA House, Tavistock Square, London, WC1H 9JR}
}

@inproceedings{ahmad-etal-2021-intent,
    title = "Intent Classification and Slot Filling for Privacy Policies",
    author = "Ahmad, Wasi  and
      Chi, Jianfeng  and
      Le, Tu  and
      Norton, Thomas  and
      Tian, Yuan  and
      Chang, Kai-Wei",
    editor = "Zong, Chengqing  and
      Xia, Fei  and
      Li, Wenjie  and
      Navigli, Roberto",
    booktitle = "Proceedings of the 59th Annual Meeting of the Association for Computational Linguistics and the 11th International Joint Conference on Natural Language Processing (Volume 1: Long Papers)",
    month = aug,
    year = "2021",
    address = "Online",
    publisher = "Association for Computational Linguistics",
    url = "https://aclanthology.org/2021.acl-long.340/",
    doi = "10.18653/v1/2021.acl-long.340",
    pages = "4402--4417",
}

@inproceedings{tang-etal-2023-finentity,
    title = "{F}in{E}ntity: Entity-level Sentiment Classification for Financial Texts",
    author = "Tang, Yixuan  and
      Yang, Yi  and
      Huang, Allen  and
      Tam, Andy  and
      Tang, Justin",
    editor = "Bouamor, Houda  and
      Pino, Juan  and
      Bali, Kalika",
    booktitle = "Proceedings of the 2023 Conference on Empirical Methods in Natural Language Processing",
    month = dec,
    year = "2023",
    address = "Singapore",
    publisher = "Association for Computational Linguistics",
    url = "https://aclanthology.org/2023.emnlp-main.956/",
    doi = "10.18653/v1/2023.emnlp-main.956",
    pages = "15465--15471",
}

@inproceedings{hamad-etal-2024-fire,
    title = "{FIRE}: A Dataset for Financial Relation Extraction",
    author = "Hamad, Hassan  and
      Thakur, Abhinav Kumar  and
      Kolleri, Nijil  and
      Pulikodan, Sujith  and
      Chugg, Keith",
    editor = "Duh, Kevin  and
      Gomez, Helena  and
      Bethard, Steven",
    booktitle = "Findings of the Association for Computational Linguistics: NAACL 2024",
    month = jun,
    year = "2024",
    address = "Mexico City, Mexico",
    publisher = "Association for Computational Linguistics",
    url = "https://aclanthology.org/2024.findings-naacl.230/",
    doi = "10.18653/v1/2024.findings-naacl.230",
    pages = "3628--3642",
}

@inproceedings{lim-etal-2017-malwaretextdb,
    title = "{M}alware{T}ext{DB}: A Database for Annotated Malware Articles",
    author = "Lim, Swee Kiat  and
      Muis, Aldrian Obaja  and
      Lu, Wei  and
      Ong, Chen Hui",
    editor = "Barzilay, Regina  and
      Kan, Min-Yen",
    booktitle = "Proceedings of the 55th Annual Meeting of the Association for Computational Linguistics (Volume 1: Long Papers)",
    month = jul,
    year = "2017",
    address = "Vancouver, Canada",
    publisher = "Association for Computational Linguistics",
    url = "https://aclanthology.org/P17-1143/",
    doi = "10.18653/v1/P17-1143",
    pages = "1557--1567",
}

@inproceedings{satyapanich2020casie,
  title={Casie: Extracting cybersecurity event information from text},
  author={Satyapanich, Taneeya and Ferraro, Francis and Finin, Tim},
  booktitle={Proceedings of the AAAI conference on artificial intelligence},
  volume={34},
  number={05},
  pages={8749--8757},
  year={2020}
}

@inproceedings{ding-etal-2021-nerd,
    title = "Few-{NERD}: A Few-shot Named Entity Recognition Dataset",
    author = "Ding, Ning  and
      Xu, Guangwei  and
      Chen, Yulin  and
      Wang, Xiaobin  and
      Han, Xu  and
      Xie, Pengjun  and
      Zheng, Haitao  and
      Liu, Zhiyuan",
    editor = "Zong, Chengqing  and
      Xia, Fei  and
      Li, Wenjie  and
      Navigli, Roberto",
    booktitle = "Proceedings of the 59th Annual Meeting of the Association for Computational Linguistics and the 11th International Joint Conference on Natural Language Processing (Volume 1: Long Papers)",
    month = aug,
    year = "2021",
    address = "Online",
    publisher = "Association for Computational Linguistics",
    url = "https://aclanthology.org/2021.acl-long.248/",
    doi = "10.18653/v1/2021.acl-long.248",
    pages = "3198--3213",
}

@inproceedings{li-etal-2022-multispanqa,
    title = "{M}ulti{S}pan{QA}: A Dataset for Multi-Span Question Answering",
    author = "Li, Haonan  and
      Tomko, Martin  and
      Vasardani, Maria  and
      Baldwin, Timothy",
    editor = "Carpuat, Marine  and
      de Marneffe, Marie-Catherine  and
      Meza Ruiz, Ivan Vladimir",
    booktitle = "Proceedings of the 2022 Conference of the North American Chapter of the Association for Computational Linguistics: Human Language Technologies",
    month = jul,
    year = "2022",
    address = "Seattle, United States",
    publisher = "Association for Computational Linguistics",
    url = "https://aclanthology.org/2022.naacl-main.90/",
    doi = "10.18653/v1/2022.naacl-main.90",
    pages = "1250--1260",
}

@inproceedings{lynn-etal-2025-multiple,
    title = "From Multiple-Choice to Extractive {QA}: A Case Study for {E}nglish and {A}rabic",
    author = "Lynn, Teresa  and
      Altakrori, Malik H.  and
      Magdy, Samar M.  and
      Das, Rocktim Jyoti  and
      Lyu, Chenyang  and
      Nasr, Mohamed  and
      Samih, Younes  and
      Chirkunov, Kirill  and
      Aji, Alham Fikri  and
      Nakov, Preslav  and
      Godbole, Shantanu  and
      Roukos, Salim  and
      Florian, Radu  and
      Habash, Nizar",
    editor = "Rambow, Owen  and
      Wanner, Leo  and
      Apidianaki, Marianna  and
      Al-Khalifa, Hend  and
      Eugenio, Barbara Di  and
      Schockaert, Steven",
    booktitle = "Proceedings of the 31st International Conference on Computational Linguistics",
    month = jan,
    year = "2025",
    address = "Abu Dhabi, UAE",
    publisher = "Association for Computational Linguistics",
    url = "https://aclanthology.org/2025.coling-main.168/",
    pages = "2456--2477",
}

@inproceedings{yao-etal-2019-docred,
    title = "{D}oc{RED}: A Large-Scale Document-Level Relation Extraction Dataset",
    author = "Yao, Yuan  and
      Ye, Deming  and
      Li, Peng  and
      Han, Xu  and
      Lin, Yankai  and
      Liu, Zhenghao  and
      Liu, Zhiyuan  and
      Huang, Lixin  and
      Zhou, Jie  and
      Sun, Maosong",
    editor = "Korhonen, Anna  and
      Traum, David  and
      M{\`a}rquez, Llu{\'i}s",
    booktitle = "Proceedings of the 57th Annual Meeting of the Association for Computational Linguistics",
    month = jul,
    year = "2019",
    address = "Florence, Italy",
    publisher = "Association for Computational Linguistics",
    url = "https://aclanthology.org/P19-1074/",
    doi = "10.18653/v1/P19-1074",
    pages = "764--777",
}

@inproceedings{gonzalez2021panoptic,
  title={Panoptic narrative grounding},
  author={Gonz{\'a}lez, Cristina and Ayobi, Nicol{\'a}s and Hern{\'a}ndez, Isabela and Hern{\'a}ndez, Jos{\'e} and Pont-Tuset, Jordi and Arbel{\'a}ez, Pablo},
  booktitle={Proceedings of the IEEE/CVF International Conference on Computer Vision},
  pages={1364--1373},
  year={2021}
}

@inproceedings{plummer2015flickr30k,
  title={Flickr30k entities: Collecting region-to-phrase correspondences for richer image-to-sentence models},
  author={Plummer, Bryan A and Wang, Liwei and Cervantes, Chris M and Caicedo, Juan C and Hockenmaier, Julia and Lazebnik, Svetlana},
  booktitle={Proceedings of the IEEE international conference on computer vision},
  pages={2641--2649},
  year={2015}
}

@inproceedings{caselli-vossen-2017-event,
    title = "The Event {S}tory{L}ine Corpus: A New Benchmark for Causal and Temporal Relation Extraction",
    author = "Caselli, Tommaso  and
      Vossen, Piek",
    booktitle = "Proceedings of the Events and Stories in the News Workshop",
    month = aug,
    year = "2017",
    address = "Vancouver, Canada",
    publisher = "Association for Computational Linguistics",
    url = "https://www.aclweb.org/anthology/W17-2711",
    doi = "10.18653/v1/W17-2711",
    pages = "77--86",
}

@inproceedings{
    le2024constrained,
    title={Constrained Decoding for Cross-lingual Label Projection},
    author={Duong Minh Le and Yang Chen and Alan Ritter and Wei Xu},
    booktitle={The Twelfth International Conference on Learning Representations},
    year={2024},
    url={https://openreview.net/forum?id=DayPQKXaQk}
}

@inproceedings{chen-etal-2025-translation,
    title = "Translation and Fusion Improves Cross-lingual Information Extraction",
    author = "Chen, Yang  and
      Shah, Vedaant  and
      Ritter, Alan",
    editor = "Che, Wanxiang  and
      Nabende, Joyce  and
      Shutova, Ekaterina  and
      Pilehvar, Mohammad Taher",
    booktitle = "Proceedings of the 63rd Annual Meeting of the Association for Computational Linguistics (Volume 1: Long Papers)",
    month = jul,
    year = "2025",
    address = "Vienna, Austria",
    publisher = "Association for Computational Linguistics",
    url = "https://aclanthology.org/2025.acl-long.382/",
    doi = "10.18653/v1/2025.acl-long.382",
    pages = "7744--7764",
    ISBN = "979-8-89176-251-0",
}

@inproceedings{parekh-etal-2024-contextual,
    title = "Contextual Label Projection for Cross-Lingual Structured Prediction",
    author = "Parekh, Tanmay  and
      Hsu, I-Hung  and
      Huang, Kuan-Hao  and
      Chang, Kai-Wei  and
      Peng, Nanyun",
    editor = "Duh, Kevin  and
      Gomez, Helena  and
      Bethard, Steven",
    booktitle = "Proceedings of the 2024 Conference of the North American Chapter of the Association for Computational Linguistics: Human Language Technologies (Volume 1: Long Papers)",
    month = jun,
    year = "2024",
    address = "Mexico City, Mexico",
    publisher = "Association for Computational Linguistics",
    url = "https://aclanthology.org/2024.naacl-long.321/",
    doi = "10.18653/v1/2024.naacl-long.321",
    pages = "5738--5757",
}

@inproceedings{k-etal-2026-just,
    title = "Just Use {XML}: Revisiting Joint Translation and Label Projection",
    author = "K, Thennal D  and
      Biemann, Chris  and
      Hatzel, Hans Ole",
    editor = "Liakata, Maria  and
      Moreira, Viviane P.  and
      Zhang, Jiajun  and
      Jurgens, David",
    booktitle = "Findings of the {A}ssociation for {C}omputational {L}inguistics: {ACL} 2026",
    month = jul,
    year = "2026",
    address = "San Diego, California, United States",
    publisher = "Association for Computational Linguistics",
    url = "https://aclanthology.org/2026.findings-acl.1721/",
    doi = "10.18653/v1/2026.findings-acl.1721",
    pages = "34461--34478",
    ISBN = "979-8-89176-395-1"
}

@inproceedings{chen-etal-2023-frustratingly,
    title = "Frustratingly Easy Label Projection for Cross-lingual Transfer",
    author = "Chen, Yang  and
      Jiang, Chao  and
      Ritter, Alan  and
      Xu, Wei",
    editor = "Rogers, Anna  and
      Boyd-Graber, Jordan  and
      Okazaki, Naoaki",
    booktitle = "Findings of the Association for Computational Linguistics: ACL 2023",
    month = jul,
    year = "2023",
    address = "Toronto, Canada",
    publisher = "Association for Computational Linguistics",
    url = "https://aclanthology.org/2023.findings-acl.357/",
    doi = "10.18653/v1/2023.findings-acl.357",
    pages = "5775--5796",
}

@inproceedings{juraska-etal-2024-metricx,
    title = "{M}etric{X}-24: The {G}oogle Submission to the {WMT} 2024 Metrics Shared Task",
    author = "Juraska, Juraj  and
      Deutsch, Daniel  and
      Finkelstein, Mara  and
      Freitag, Markus",
    editor = "Haddow, Barry  and
      Kocmi, Tom  and
      Koehn, Philipp  and
      Monz, Christof",
    booktitle = "Proceedings of the Ninth Conference on Machine Translation",
    month = nov,
    year = "2024",
    address = "Miami, Florida, USA",
    publisher = "Association for Computational Linguistics",
    url = "https://aclanthology.org/2024.wmt-1.35",
    pages = "492--504",
}

@article{guerreiro-etal-2024-xcomet,
    title = "xcomet: Transparent Machine Translation Evaluation through Fine-grained Error Detection",
    author = "Guerreiro, Nuno M.  and
      Rei, Ricardo  and
      Stigt, Daan van  and
      Coheur, Luisa  and
      Colombo, Pierre  and
      Martins, Andr{\'e} F. T.",
    journal = "Transactions of the Association for Computational Linguistics",
    volume = "12",
    year = "2024",
    address = "Cambridge, MA",
    publisher = "MIT Press",
    url = "https://aclanthology.org/2024.tacl-1.54/",
    doi = "10.1162/tacl_a_00683",
    pages = "979--995",
}

@inproceedings{garcia-ferrero-etal-2023-projection,
    title = "{T}-Projection: High Quality Annotation Projection for Sequence Labeling Tasks",
    author = "Garc{\'i}a-Ferrero, Iker  and
      Agerri, Rodrigo  and
      Rigau, German",
    editor = "Bouamor, Houda  and
      Pino, Juan  and
      Bali, Kalika",
    booktitle = "Findings of the Association for Computational Linguistics: EMNLP 2023",
    month = dec,
    year = "2023",
    address = "Singapore",
    publisher = "Association for Computational Linguistics",
    url = "https://aclanthology.org/2023.findings-emnlp.1015/",
    doi = "10.18653/v1/2023.findings-emnlp.1015",
    pages = "15203--15217",
}

@inproceedings{goffredo-etal-2023-argument,
    title = "Argument-based Detection and Classification of Fallacies in Political Debates",
    author = "Goffredo, Pierpaolo  and
      Chaves, Mariana  and
      Villata, Serena  and
      Cabrio, Elena",
    editor = "Bouamor, Houda  and
      Pino, Juan  and
      Bali, Kalika",
    booktitle = "Proceedings of the 2023 Conference on Empirical Methods in Natural Language Processing",
    month = dec,
    year = "2023",
    address = "Singapore",
    publisher = "Association for Computational Linguistics",
    url = "https://aclanthology.org/2023.emnlp-main.684/",
    doi = "10.18653/v1/2023.emnlp-main.684",
    pages = "11101--11112",
}

@inproceedings{sundriyal-etal-2022-empowering,
    title = "Empowering the Fact-checkers! Automatic Identification of Claim Spans on {T}witter",
    author = "Sundriyal, Megha  and
      Kulkarni, Atharva  and
      Pulastya, Vaibhav  and
      Akhtar, Md. Shad  and
      Chakraborty, Tanmoy",
    editor = "Goldberg, Yoav  and
      Kozareva, Zornitsa  and
      Zhang, Yue",
    booktitle = "Proceedings of the 2022 Conference on Empirical Methods in Natural Language Processing",
    month = dec,
    year = "2022",
    address = "Abu Dhabi, United Arab Emirates",
    publisher = "Association for Computational Linguistics",
    url = "https://aclanthology.org/2022.emnlp-main.525/",
    doi = "10.18653/v1/2022.emnlp-main.525",
    pages = "7701--7715",
}

@article{team2025gemma,
  title={Gemma 3 technical report},
  author={Team, Gemma and Kamath, Aishwarya and Ferret, Johan and Pathak, Shreya and Vieillard, Nino and Merhej, Ramona and Perrin, Sarah and Matejovicova, Tatiana and Ram{\'e}, Alexandre and Rivi{\`e}re, Morgane and others},
  journal={arXiv preprint arXiv:2503.19786},
  year={2025}
}

@article{yang2025qwen3,
  title={Qwen3 technical report},
  author={Yang, An and Li, Anfeng and Yang, Baosong and Zhang, Beichen and Hui, Binyuan and Zheng, Bo and Yu, Bowen and Gao, Chang and Huang, Chengen and Lv, Chenxu and others},
  journal={arXiv preprint arXiv:2505.09388},
  year={2025}
}

@article{grattafiori2024llama,
  title={The llama 3 herd of models},
  author={Grattafiori, Aaron and Dubey, Abhimanyu and Jauhri, Abhinav and Pandey, Abhinav and Kadian, Abhishek and Al-Dahle, Ahmad and Letman, Aiesha and Mathur, Akhil and Schelten, Alan and Vaughan, Alex and others},
  journal={arXiv preprint arXiv:2407.21783},
  year={2024}
}

@inproceedings{kalamkar-etal-2022-named,
    title = "Named Entity Recognition in {I}ndian court judgments",
    author = "Kalamkar, Prathamesh  and
      Agarwal, Astha  and
      Tiwari, Aman  and
      Gupta, Smita  and
      Karn, Saurabh  and
      Raghavan, Vivek",
    editor = "Aletras, Nikolaos  and
      Chalkidis, Ilias  and
      Barrett, Leslie  and
      Goanț{\u{a}}, C{\u{a}}t{\u{a}}lina  and
      Preoțiuc-Pietro, Daniel",
    booktitle = "Proceedings of the Natural Legal Language Processing Workshop 2022",
    month = dec,
    year = "2022",
    address = "Abu Dhabi, United Arab Emirates (Hybrid)",
    publisher = "Association for Computational Linguistics",
    url = "https://aclanthology.org/2022.nllp-1.15/",
    doi = "10.18653/v1/2022.nllp-1.15",
    pages = "184--193",
}

@inproceedings{fetahu-etal-2023-multiconer,
    title = "{M}ulti{C}o{NER} v2: a Large Multilingual dataset for Fine-grained and Noisy Named Entity Recognition",
    author = "Fetahu, Besnik  and
      Chen, Zhiyu  and
      Kar, Sudipta  and
      Rokhlenko, Oleg  and
      Malmasi, Shervin",
    editor = "Bouamor, Houda  and
      Pino, Juan  and
      Bali, Kalika",
    booktitle = "Findings of the Association for Computational Linguistics: EMNLP 2023",
    month = dec,
    year = "2023",
    address = "Singapore",
    publisher = "Association for Computational Linguistics",
    url = "https://aclanthology.org/2023.findings-emnlp.134/",
    doi = "10.18653/v1/2023.findings-emnlp.134",
    pages = "2027--2051",
}

@inproceedings{hoang-etal-2023-vihos,
    title = "{V}i{HOS}: Hate Speech Spans Detection for {V}ietnamese",
    author = "Hoang, Phu Gia  and
      Luu, Canh Duc  and
      Tran, Khanh Quoc  and
      Nguyen, Kiet Van  and
      Nguyen, Ngan Luu-Thuy",
    editor = "Vlachos, Andreas  and
      Augenstein, Isabelle",
    booktitle = "Proceedings of the 17th Conference of the European Chapter of the Association for Computational Linguistics",
    month = may,
    year = "2023",
    address = "Dubrovnik, Croatia",
    publisher = "Association for Computational Linguistics",
    url = "https://aclanthology.org/2023.eacl-main.47/",
    doi = "10.18653/v1/2023.eacl-main.47",
    pages = "652--669",
}

@inproceedings{jeong-etal-2022-kold,
    title = "{KOLD}: {K}orean Offensive Language Dataset",
    author = "Jeong, Younghoon  and
      Oh, Juhyun  and
      Lee, Jongwon  and
      Ahn, Jaimeen  and
      Moon, Jihyung  and
      Park, Sungjoon  and
      Oh, Alice",
    editor = "Goldberg, Yoav  and
      Kozareva, Zornitsa  and
      Zhang, Yue",
    booktitle = "Proceedings of the 2022 Conference on Empirical Methods in Natural Language Processing",
    month = dec,
    year = "2022",
    address = "Abu Dhabi, United Arab Emirates",
    publisher = "Association for Computational Linguistics",
    url = "https://aclanthology.org/2022.emnlp-main.744/",
    doi = "10.18653/v1/2022.emnlp-main.744",
    pages = "10818--10833",
}

@inproceedings{blevins-etal-2024-breaking,
    title = "Breaking the Curse of Multilinguality with Cross-lingual Expert Language Models",
    author = "Blevins, Terra  and
      Limisiewicz, Tomasz  and
      Gururangan, Suchin  and
      Li, Margaret  and
      Gonen, Hila  and
      Smith, Noah A.  and
      Zettlemoyer, Luke",
    editor = "Al-Onaizan, Yaser  and
      Bansal, Mohit  and
      Chen, Yun-Nung",
    booktitle = "Proceedings of the 2024 Conference on Empirical Methods in Natural Language Processing",
    month = nov,
    year = "2024",
    address = "Miami, Florida, USA",
    publisher = "Association for Computational Linguistics",
    url = "https://aclanthology.org/2024.emnlp-main.604/",
    doi = "10.18653/v1/2024.emnlp-main.604",
    pages = "10822--10837",
}

@inproceedings{conneau-etal-2020-unsupervised,
    title = "Unsupervised Cross-lingual Representation Learning at Scale",
    author = "Conneau, Alexis  and
      Khandelwal, Kartikay  and
      Goyal, Naman  and
      Chaudhary, Vishrav  and
      Wenzek, Guillaume  and
      Guzm{\'a}n, Francisco  and
      Grave, Edouard  and
      Ott, Myle  and
      Zettlemoyer, Luke  and
      Stoyanov, Veselin",
    editor = "Jurafsky, Dan  and
      Chai, Joyce  and
      Schluter, Natalie  and
      Tetreault, Joel",
    booktitle = "Proceedings of the 58th Annual Meeting of the Association for Computational Linguistics",
    month = jul,
    year = "2020",
    address = "Online",
    publisher = "Association for Computational Linguistics",
    url = "https://aclanthology.org/2020.acl-main.747/",
    doi = "10.18653/v1/2020.acl-main.747",
    pages = "8440--8451",
}

@inproceedings{fitzgerald-etal-2023-massive,
    title = "{MASSIVE}: A 1{M}-Example Multilingual Natural Language Understanding Dataset with 51 Typologically-Diverse Languages",
    author = "FitzGerald, Jack  and
      Hench, Christopher  and
      Peris, Charith  and
      Mackie, Scott  and
      Rottmann, Kay  and
      Sanchez, Ana  and
      Nash, Aaron  and
      Urbach, Liam  and
      Kakarala, Vishesh  and
      Singh, Richa  and
      Ranganath, Swetha  and
      Crist, Laurie  and
      Britan, Misha  and
      Leeuwis, Wouter  and
      Tur, Gokhan  and
      Natarajan, Prem",
    editor = "Rogers, Anna  and
      Boyd-Graber, Jordan  and
      Okazaki, Naoaki",
    booktitle = "Proceedings of the 61st Annual Meeting of the Association for Computational Linguistics (Volume 1: Long Papers)",
    month = jul,
    year = "2023",
    address = "Toronto, Canada",
    publisher = "Association for Computational Linguistics",
    url = "https://aclanthology.org/2023.acl-long.235/",
    doi = "10.18653/v1/2023.acl-long.235",
    pages = "4277--4302",
}

@inproceedings{huguet-cabot-etal-2023-red,
    title = "{RED}$^{\textrm{FM}}$: a Filtered and Multilingual Relation Extraction Dataset",
    author = "Huguet Cabot, Pere-Llu{\'i}s  and
      Tedeschi, Simone  and
      Ngonga Ngomo, Axel-Cyrille  and
      Navigli, Roberto",
    editor = "Rogers, Anna  and
      Boyd-Graber, Jordan  and
      Okazaki, Naoaki",
    booktitle = "Proceedings of the 61st Annual Meeting of the Association for Computational Linguistics (Volume 1: Long Papers)",
    month = jul,
    year = "2023",
    address = "Toronto, Canada",
    publisher = "Association for Computational Linguistics",
    url = "https://aclanthology.org/2023.acl-long.237/",
    doi = "10.18653/v1/2023.acl-long.237",
    pages = "4326--4343",
}

@inproceedings{bai-etal-2025-state,
    title = "{STATE} {T}oxi{CN}: A Benchmark for Span-level Target-Aware Toxicity Extraction in {C}hinese Hate Speech Detection",
    author = "Bai, Zewen  and
      Yang, Liang  and
      Yin, Shengdi  and
      Lu, Junyu  and
      Zeng, Jingjie  and
      Zhu, Haohao  and
      Sun, Yuanyuan  and
      Lin, Hongfei",
    editor = "Che, Wanxiang  and
      Nabende, Joyce  and
      Shutova, Ekaterina  and
      Pilehvar, Mohammad Taher",
    booktitle = "Findings of the Association for Computational Linguistics: ACL 2025",
    month = jul,
    year = "2025",
    address = "Vienna, Austria",
    publisher = "Association for Computational Linguistics",
    url = "https://aclanthology.org/2025.findings-acl.532/",
    doi = "10.18653/v1/2025.findings-acl.532",
    pages = "10206--10219",
    ISBN = "979-8-89176-256-5",
}

@article{zouhar2024ai,
  title={AI-assisted human evaluation of machine translation},
  author={Zouhar, Vil{\'e}m and Kocmi, Tom and Sachan, Mrinmaya},
  journal={arXiv preprint arXiv:2406.12419},
  year={2024}
}

@inproceedings{Magnini2021TheEP,
  title={The E3C Project: European Clinical Case Corpus},
  author={Bernardo Magnini and Bego{\~n}a Altuna and Alberto Lavelli and Manuela Speranza and Roberto Zanoli},
  booktitle={Annual Conference of the Spanish Society for Natural Language Processing},
  year={2021},
  url={https://api.semanticscholar.org/CorpusID:248700142}
}

@inproceedings{mhaske-etal-2023-naamapadam,
    title = "Naamapadam: A Large-Scale Named Entity Annotated Data for {I}ndic Languages",
    author = "Mhaske, Arnav  and
      Kedia, Harshit  and
      Doddapaneni, Sumanth  and
      Khapra, Mitesh M.  and
      Kumar, Pratyush  and
      Murthy, Rudra  and
      Kunchukuttan, Anoop",
    editor = "Rogers, Anna  and
      Boyd-Graber, Jordan  and
      Okazaki, Naoaki",
    booktitle = "Proceedings of the 61st Annual Meeting of the Association for Computational Linguistics (Volume 1: Long Papers)",
    month = jul,
    year = "2023",
    address = "Toronto, Canada",
    publisher = "Association for Computational Linguistics",
    url = "https://aclanthology.org/2023.acl-long.582/",
    doi = "10.18653/v1/2023.acl-long.582",
    pages = "10441--10456",
}

@inproceedings{doddapaneni-etal-2023-towards,
    title = "Towards Leaving No {I}ndic Language Behind: Building Monolingual Corpora, Benchmark and Models for {I}ndic Languages",
    author = "Doddapaneni, Sumanth  and
      Aralikatte, Rahul  and
      Ramesh, Gowtham  and
      Goyal, Shreya  and
      Khapra, Mitesh M.  and
      Kunchukuttan, Anoop  and
      Kumar, Pratyush",
    editor = "Rogers, Anna  and
      Boyd-Graber, Jordan  and
      Okazaki, Naoaki",
    booktitle = "Proceedings of the 61st Annual Meeting of the Association for Computational Linguistics (Volume 1: Long Papers)",
    month = jul,
    year = "2023",
    address = "Toronto, Canada",
    publisher = "Association for Computational Linguistics",
    url = "https://aclanthology.org/2023.acl-long.693/",
    doi = "10.18653/v1/2023.acl-long.693",
    pages = "12402--12426",
}

@inproceedings{vazquez-etal-2025-semeval,
    title = "{S}em{E}val-2025 Task 3: Mu-{SHROOM}, the Multilingual Shared-task on Hallucinations and Related Observable Overgeneration Mistakes",
    author = {Vazquez, Raul  and
      Mickus, Timothee  and
      Zosa, Elaine  and
      Vahtola, Teemu  and
      Tiedemann, J{\"o}rg  and
      Sinha, Aman  and
      Segonne, Vincent  and
      Sanchez - Vega, Fernando  and
      Raganato, Alessandro  and
      Libovick{\'y}, Jind{\v{r}}ich  and
      Karlgren, Jussi  and
      Ji, Shaoxiong  and
      Helcl, Jind{\v{r}}ich  and
      Guillou, Liane  and
      De Gibert, Ona  and
      Bengoetxea, Jaione  and
      Attieh, Joseph  and
      Apidianaki, Marianna},
    editor = "Rosenthal, Sara  and
      Ros{\'a}, Aiala  and
      Ghosh, Debanjan  and
      Zampieri, Marcos",
    booktitle = "Proceedings of the 19th International Workshop on Semantic Evaluation (SemEval-2025)",
    month = jul,
    year = "2025",
    address = "Vienna, Austria",
    publisher = "Association for Computational Linguistics",
    url = "https://aclanthology.org/2025.semeval-1.322/",
    pages = "2472--2497",
    ISBN = "979-8-89176-273-2",
}

@inproceedings{rykov-etal-2025-models,
    title = "When Models Lie, We Learn: Multilingual Span-Level Hallucination Detection with {P}silo{QA}",
    author = "Rykov, Elisei  and
      Petrushina, Kseniia  and
      Savkin, Maksim  and
      Olisov, Valerii  and
      Vazhentsev, Artem  and
      Titova, Kseniia  and
      Panchenko, Alexander  and
      Konovalov, Vasily  and
      Belikova, Julia",
    editor = "Christodoulopoulos, Christos  and
      Chakraborty, Tanmoy  and
      Rose, Carolyn  and
      Peng, Violet",
    booktitle = "Findings of the Association for Computational Linguistics: EMNLP 2025",
    month = nov,
    year = "2025",
    address = "Suzhou, China",
    publisher = "Association for Computational Linguistics",
    url = "https://aclanthology.org/2025.findings-emnlp.626/",
    doi = "10.18653/v1/2025.findings-emnlp.626",
    pages = "11663--11682",
    ISBN = "979-8-89176-335-7",
}

@article{DOGAN20141,
title = {NCBI disease corpus: A resource for disease name recognition and concept normalization},
journal = {Journal of Biomedical Informatics},
volume = {47},
pages = {1-10},
year = {2014},
issn = {1532-0464},
doi = {https://doi.org/10.1016/j.jbi.2013.12.006},
url = {https://www.sciencedirect.com/science/article/pii/S1532046413001974},
author = {Rezarta Islamaj Doğan and Robert Leaman and Zhiyong Lu},
}

@article{10.1093/database/baw068,
    author = {Li, Jiao and Sun, Yueping and Johnson, Robin J. and Sciaky, Daniela and Wei, Chih-Hsuan and Leaman, Robert and Davis, Allan Peter and Mattingly, Carolyn J. and Wiegers, Thomas C. and Lu, Zhiyong},
    title = {BioCreative V CDR task corpus: a resource for chemical disease relation extraction},
    journal = {Database},
    volume = {2016},
    pages = {baw068},
    year = {2016},
    month = {05},
    issn = {1758-0463},
    doi = {10.1093/database/baw068},
    url = {https://doi.org/10.1093/database/baw068},
    eprint = {https://academic.oup.com/database/article-pdf/doi/10.1093/database/baw068/8224483/baw068.pdf},
}

@inproceedings{NEURIPS2023_1feb8787,
 author = {Dettmers, Tim and Pagnoni, Artidoro and Holtzman, Ari and Zettlemoyer, Luke},
 booktitle = {Advances in Neural Information Processing Systems},
 editor = {A. Oh and T. Naumann and A. Globerson and K. Saenko and M. Hardt and S. Levine},
 pages = {10088--10115},
 publisher = {Curran Associates, Inc.},
 title = {QLoRA: Efficient Finetuning of Quantized LLMs},
 url = {https://proceedings.neurips.cc/paper_files/paper/2023/file/1feb87871436031bdc0f2beaa62a049b-Paper-Conference.pdf},
 volume = {36},
 year = {2023}
}

@inproceedings{zuo-etal-2025-knowcoder,
    title = "{K}now{C}oder-{X}: Boosting Multilingual Information Extraction via Code",
    author = "Zuo, Yuxin  and
      Jiang, Wenxuan  and
      Liu, Wenxuan  and
      Li, Zixuan  and
      Bai, Long  and
      Wang, Hanbin  and
      Zeng, Yutao  and
      Jin, Xiaolong  and
      Guo, Jiafeng  and
      Cheng, Xueqi",
    editor = "Che, Wanxiang  and
      Nabende, Joyce  and
      Shutova, Ekaterina  and
      Pilehvar, Mohammad Taher",
    booktitle = "Findings of the Association for Computational Linguistics: ACL 2025",
    month = jul,
    year = "2025",
    address = "Vienna, Austria",
    publisher = "Association for Computational Linguistics",
    url = "https://aclanthology.org/2025.findings-acl.748/",
    doi = "10.18653/v1/2025.findings-acl.748",
    pages = "14486--14509",
    ISBN = "979-8-89176-256-5",
}

@inproceedings{mindermann2022prioritized,
  title={Prioritized training on points that are learnable, worth learning, and not yet learnt},
  author={Mindermann, S{\"o}ren and Brauner, Jan M and Razzak, Muhammed T and Sharma, Mrinank and Kirsch, Andreas and Xu, Winnie and H{\"o}ltgen, Benedikt and Gomez, Aidan N and Morisot, Adrien and Farquhar, Sebastian and others},
  booktitle={International Conference on Machine Learning},
  pages={15630--15649},
  year={2022},
  organization={PMLR}
}

@article{Loshchilov2015OnlineBS,
  title={Online Batch Selection for Faster Training of Neural Networks},
  author={Ilya Loshchilov and Frank Hutter},
  journal={ArXiv},
  year={2015},
  volume={abs/1511.06343},
  url={https://api.semanticscholar.org/CorpusID:5324823}
}

@InProceedings{pmlr-v119-hu20b,
  title = 	 {{XTREME}: A Massively Multilingual Multi-task Benchmark for Evaluating Cross-lingual Generalisation},
  author =       {Hu, Junjie and Ruder, Sebastian and Siddhant, Aditya and Neubig, Graham and Firat, Orhan and Johnson, Melvin},
  booktitle = 	 {Proceedings of the 37th International Conference on Machine Learning},
  pages = 	 {4411--4421},
  year = 	 {2020},
  editor = 	 {III, Hal Daumé and Singh, Aarti},
  volume = 	 {119},
  series = 	 {Proceedings of Machine Learning Research},
  month = 	 {13--18 Jul},
  publisher =    {PMLR},
  url = 	 {https://proceedings.mlr.press/v119/hu20b.html},
}

@inproceedings{
sainz2024gollie,
title={Go{LLIE}: Annotation Guidelines improve Zero-Shot Information-Extraction},
author={Oscar Sainz and Iker Garc{\'\i}a-Ferrero and Rodrigo Agerri and Oier Lopez de Lacalle and German Rigau and Eneko Agirre},
booktitle={The Twelfth International Conference on Learning Representations},
year={2024},
url={https://openreview.net/forum?id=Y3wpuxd7u9}
}

@article{wang2023instructuie,
  title={Instructuie: Multi-task instruction tuning for unified information extraction},
  author={Wang, Xiao and Zhou, Weikang and Zu, Can and Xia, Han and Chen, Tianze and Zhang, Yuansen and Zheng, Rui and Ye, Junjie and Zhang, Qi and Gui, Tao and others},
  journal={arXiv preprint arXiv:2304.08085},
  year={2023}
}

@inproceedings{gui-etal-2024-iepile,
    title = "{IEP}ile: Unearthing Large Scale Schema-Conditioned Information Extraction Corpus",
    author = "Gui, Honghao  and
      Yuan, Lin  and
      Ye, Hongbin  and
      Zhang, Ningyu  and
      Sun, Mengshu  and
      Liang, Lei  and
      Chen, Huajun",
    editor = "Ku, Lun-Wei  and
      Martins, Andre  and
      Srikumar, Vivek",
    booktitle = "Proceedings of the 62nd Annual Meeting of the Association for Computational Linguistics (Volume 2: Short Papers)",
    month = aug,
    year = "2024",
    address = "Bangkok, Thailand",
    publisher = "Association for Computational Linguistics",
    url = "https://aclanthology.org/2024.acl-short.13/",
    doi = "10.18653/v1/2024.acl-short.13",
    pages = "127--146",
}

@inproceedings{mirza-etal-2024-illuminer,
    title = "{ILLUMINER}: Instruction-tuned Large Language Models as Few-shot Intent Classifier and Slot Filler",
    author = "Mirza, Paramita  and
      Sudhi, Viju  and
      Sahoo, Soumya Ranjan  and
      Bhat, Sinchana Ramakanth",
    editor = "Calzolari, Nicoletta  and
      Kan, Min-Yen  and
      Hoste, Veronique  and
      Lenci, Alessandro  and
      Sakti, Sakriani  and
      Xue, Nianwen",
    booktitle = "Proceedings of the 2024 Joint International Conference on Computational Linguistics, Language Resources and Evaluation (LREC-COLING 2024)",
    month = may,
    year = "2024",
    address = "Torino, Italia",
    publisher = "ELRA and ICCL",
    url = "https://aclanthology.org/2024.lrec-main.758/",
    pages = "8639--8651",
}

@article{xiao2023yayi,
  title={Yayi-uie: A chat-enhanced instruction tuning framework for universal information extraction},
  author={Xiao, Xinglin and Wang, Yijie and Xu, Nan and Wang, Yuqi and Yang, Hanxuan and Wang, Minzheng and Luo, Yin and Wang, Lei and Mao, Wenji and Zeng, Daniel},
  journal={arXiv preprint arXiv:2312.15548},
  year={2023}
}

@inproceedings{ebing-glavas-2025-devil,
    title = "The Devil Is in the Word Alignment Details: On Translation-Based Cross-Lingual Transfer for Token Classification Tasks",
    author = "Ebing, Benedikt  and
      Glava{\v{s}}, Goran",
    editor = "Che, Wanxiang  and
      Nabende, Joyce  and
      Shutova, Ekaterina  and
      Pilehvar, Mohammad Taher",
    booktitle = "Findings of the Association for Computational Linguistics: ACL 2025",
    month = jul,
    year = "2025",
    address = "Vienna, Austria",
    publisher = "Association for Computational Linguistics",
    url = "https://aclanthology.org/2025.findings-acl.931/",
    doi = "10.18653/v1/2025.findings-acl.931",
    pages = "18111--18128",
    ISBN = "979-8-89176-256-5",
}

@inproceedings{zhang-etal-2024-enhancing-multilingual,
    title = "Enhancing Multilingual Capabilities of Large Language Models through Self-Distillation from Resource-Rich Languages",
    author = "Zhang, Yuanchi  and
      Wang, Yile  and
      Liu, Zijun  and
      Wang, Shuo  and
      Wang, Xiaolong  and
      Li, Peng  and
      Sun, Maosong  and
      Liu, Yang",
    editor = "Ku, Lun-Wei  and
      Martins, Andre  and
      Srikumar, Vivek",
    booktitle = "Proceedings of the 62nd Annual Meeting of the Association for Computational Linguistics (Volume 1: Long Papers)",
    month = aug,
    year = "2024",
    address = "Bangkok, Thailand",
    publisher = "Association for Computational Linguistics",
    url = "https://aclanthology.org/2024.acl-long.603/",
    doi = "10.18653/v1/2024.acl-long.603",
    pages = "11189--11204",
}

@inproceedings{peter-etal-2023-theres,
    title = "There{'}s No Data like Better Data: Using {QE} Metrics for {MT} Data Filtering",
    author = "Peter, Jan-Thorsten  and
      Vilar, David  and
      Deutsch, Daniel  and
      Finkelstein, Mara  and
      Juraska, Juraj  and
      Freitag, Markus",
    editor = "Koehn, Philipp  and
      Haddow, Barry  and
      Kocmi, Tom  and
      Monz, Christof",
    booktitle = "Proceedings of the Eighth Conference on Machine Translation",
    month = dec,
    year = "2023",
    address = "Singapore",
    publisher = "Association for Computational Linguistics",
    url = "https://aclanthology.org/2023.wmt-1.50/",
    doi = "10.18653/v1/2023.wmt-1.50",
    pages = "561--577",
}

@inproceedings{lee-etal-2018-semi,
    title = "Semi-supervised Training Data Generation for Multilingual Question Answering",
    author = "Lee, Kyungjae  and
      Yoon, Kyoungho  and
      Park, Sunghyun  and
      Hwang, Seung-won",
    editor = "Calzolari, Nicoletta  and
      Choukri, Khalid  and
      Cieri, Christopher  and
      Declerck, Thierry  and
      Goggi, Sara  and
      Hasida, Koiti  and
      Isahara, Hitoshi  and
      Maegaard, Bente  and
      Mariani, Joseph  and
      Mazo, H{\'e}l{\`e}ne  and
      Moreno, Asuncion  and
      Odijk, Jan  and
      Piperidis, Stelios  and
      Tokunaga, Takenobu",
    booktitle = "Proceedings of the Eleventh International Conference on Language Resources and Evaluation ({LREC} 2018)",
    month = may,
    year = "2018",
    address = "Miyazaki, Japan",
    publisher = "European Language Resources Association (ELRA)",
    url = "https://aclanthology.org/L18-1437/"
}

@inproceedings{fei-etal-2020-cross,
    title = "Cross-Lingual Semantic Role Labeling with High-Quality Translated Training Corpus",
    author = "Fei, Hao  and
      Zhang, Meishan  and
      Ji, Donghong",
    editor = "Jurafsky, Dan  and
      Chai, Joyce  and
      Schluter, Natalie  and
      Tetreault, Joel",
    booktitle = "Proceedings of the 58th Annual Meeting of the Association for Computational Linguistics",
    month = jul,
    year = "2020",
    address = "Online",
    publisher = "Association for Computational Linguistics",
    url = "https://aclanthology.org/2020.acl-main.627/",
    doi = "10.18653/v1/2020.acl-main.627",
    pages = "7014--7026",
}

@inproceedings{zhou-etal-2025-davir,
    title = "{D}av{IR}: Data Selection via Implicit Reward for Large Language Models",
    author = "Zhou, Haotian  and
      Liu, Tingkai  and
      Ma, Qianli  and
      Zhang, Yufeng  and
      Yuan, Jianbo  and
      Liu, Pengfei  and
      You, Yang  and
      Yang, Hongxia",
    editor = "Che, Wanxiang  and
      Nabende, Joyce  and
      Shutova, Ekaterina  and
      Pilehvar, Mohammad Taher",
    booktitle = "Proceedings of the 63rd Annual Meeting of the Association for Computational Linguistics (Volume 1: Long Papers)",
    month = jul,
    year = "2025",
    address = "Vienna, Austria",
    publisher = "Association for Computational Linguistics",
    url = "https://aclanthology.org/2025.acl-long.452/",
    doi = "10.18653/v1/2025.acl-long.452",
    pages = "9220--9237",
    ISBN = "979-8-89176-251-0",
}

@inproceedings{heineman-etal-2023-thresh,
    title = "Thresh: A Unified, Customizable and Deployable Platform for Fine-Grained Text Evaluation",
    author = "Heineman, David  and
      Dou, Yao  and
      Xu, Wei",
    editor = "Feng, Yansong  and
      Lefever, Els",
    booktitle = "Proceedings of the 2023 Conference on Empirical Methods in Natural Language Processing: System Demonstrations",
    month = dec,
    year = "2023",
    address = "Singapore",
    publisher = "Association for Computational Linguistics",
    url = "https://aclanthology.org/2023.emnlp-demo.30/",
    doi = "10.18653/v1/2023.emnlp-demo.30",
    pages = "336--345",
}

@inproceedings{
chen2024alpagasus,
title={AlpaGasus: Training a Better Alpaca with Fewer Data},
author={Lichang Chen and Shiyang Li and Jun Yan and Hai Wang and Kalpa Gunaratna and Vikas Yadav and Zheng Tang and Vijay Srinivasan and Tianyi Zhou and Heng Huang and Hongxia Jin},
booktitle={The Twelfth International Conference on Learning Representations},
year={2024},
url={https://openreview.net/forum?id=FdVXgSJhvz}
}

@inproceedings{
zhou2023lima,
title={{LIMA}: Less Is More for Alignment},
author={Chunting Zhou and Pengfei Liu and Puxin Xu and Srini Iyer and Jiao Sun and Yuning Mao and Xuezhe Ma and Avia Efrat and Ping Yu and LILI YU and Susan Zhang and Gargi Ghosh and Mike Lewis and Luke Zettlemoyer and Omer Levy},
booktitle={Thirty-seventh Conference on Neural Information Processing Systems},
year={2023},
url={https://openreview.net/forum?id=KBMOKmX2he}
}

@inproceedings{
xia2024less,
title={{LESS}: Selecting Influential Data for Targeted Instruction Tuning},
author={Mengzhou Xia and Sadhika Malladi and Suchin Gururangan and Sanjeev Arora and Danqi Chen},
booktitle={Forty-first International Conference on Machine Learning},
year={2024},
url={https://openreview.net/forum?id=PG5fV50maR}
}

@article{Du2023MoDSMD,
  title={MoDS: Model-oriented Data Selection for Instruction Tuning},
  author={Qianlong Du and Chengqing Zong and Jiajun Zhang},
  journal={ArXiv},
  year={2023},
  volume={abs/2311.15653},
  url={https://api.semanticscholar.org/CorpusID:265457248}
}

@inproceedings{li-etal-2026-congrad,
    title = "{CONGRAD}: Conflicting Gradient Filtering for Multilingual Preference Alignment",
    author = "Li, Jiangnan  and
      Vu, Thuy-Trang  and
      Herold, Christian  and
      Tebbifakhr, Amirhossein  and
      Khadivi, Shahram  and
      Haffari, Gholamreza",
    editor = "Demberg, Vera  and
      Inui, Kentaro  and
      Marquez, Llu{\'i}s",
    booktitle = "Proceedings of the 19th Conference of the {E}uropean Chapter of the {A}ssociation for {C}omputational {L}inguistics (Volume 1: Long Papers)",
    month = mar,
    year = "2026",
    address = "Rabat, Morocco",
    publisher = "Association for Computational Linguistics",
    url = "https://aclanthology.org/2026.eacl-long.299/",
    doi = "10.18653/v1/2026.eacl-long.299",
    pages = "6371--6387",
    ISBN = "979-8-89176-380-7",
}

@inproceedings{10.24963/ijcai.2025/928,
author = {Zhang, Jia and Zhang, Chen-Xi and Liu, Yao and Jin, Yi-Xuan and Yang, Xiao-Wen and Zheng, Bo and Liu, Yi and Guo, Lan-Zhe},
title = {D3: diversity, difficulty, and dependability-aware data selection for sample-efficient llm instruction tuning},
year = {2025},
isbn = {978-1-956792-06-5},
url = {https://doi.org/10.24963/ijcai.2025/928},
doi = {10.24963/ijcai.2025/928},
booktitle = {Proceedings of the Thirty-Fourth International Joint Conference on Artificial Intelligence},
articleno = {928},
numpages = {9},
location = {Montreal, Canada},
series = {IJCAI '25}
}

@inproceedings{
cao2024instruction,
title={Instruction Mining: Instruction Data Selection for Tuning Large Language Models},
author={Yihan Cao and Yanbin Kang and Chi Wang and Lichao Sun},
booktitle={First Conference on Language Modeling},
year={2024},
url={https://openreview.net/forum?id=wF6k0aWjAu}
}

@inproceedings{chen-etal-2025-mig,
    title = "{MIG}: Automatic Data Selection for Instruction Tuning by Maximizing Information Gain in Semantic Space",
    author = "Chen, Yicheng  and
      Li, Yining  and
      Hu, Kai  and
      Zerun, Ma  and
      HaochenYe, HaochenYe  and
      Chen, Kai",
    editor = "Che, Wanxiang  and
      Nabende, Joyce  and
      Shutova, Ekaterina  and
      Pilehvar, Mohammad Taher",
    booktitle = "Findings of the Association for Computational Linguistics: ACL 2025",
    month = jul,
    year = "2025",
    address = "Vienna, Austria",
    publisher = "Association for Computational Linguistics",
    url = "https://aclanthology.org/2025.findings-acl.515/",
    doi = "10.18653/v1/2025.findings-acl.515",
    pages = "9902--9915",
    ISBN = "979-8-89176-256-5",
}

@inproceedings{li-etal-2024-quantity,
    title = "From Quantity to Quality: Boosting {LLM} Performance with Self-Guided Data Selection for Instruction Tuning",
    author = "Li, Ming  and
      Zhang, Yong  and
      Li, Zhitao  and
      Chen, Jiuhai  and
      Chen, Lichang  and
      Cheng, Ning  and
      Wang, Jianzong  and
      Zhou, Tianyi  and
      Xiao, Jing",
    editor = "Duh, Kevin  and
      Gomez, Helena  and
      Bethard, Steven",
    booktitle = "Proceedings of the 2024 Conference of the North American Chapter of the Association for Computational Linguistics: Human Language Technologies (Volume 1: Long Papers)",
    month = jun,
    year = "2024",
    address = "Mexico City, Mexico",
    publisher = "Association for Computational Linguistics",
    url = "https://aclanthology.org/2024.naacl-long.421/",
    doi = "10.18653/v1/2024.naacl-long.421",
    pages = "7602--7635",
}

@inproceedings{
liu2024what,
title={What Makes Good Data for Alignment? A Comprehensive Study of Automatic Data Selection in Instruction Tuning},
author={Wei Liu and Weihao Zeng and Keqing He and Yong Jiang and Junxian He},
booktitle={The Twelfth International Conference on Learning Representations},
year={2024},
url={https://openreview.net/forum?id=BTKAeLqLMw}
}

@inproceedings{
pang2025improving,
title={Improving Data Efficiency via Curating {LLM}-Driven Rating Systems},
author={Jinlong Pang and Jiaheng Wei and Ankit Shah and Zhaowei Zhu and Yaxuan Wang and Chen Qian and Yang Liu and Yujia Bao and Wei Wei},
booktitle={The Thirteenth International Conference on Learning Representations},
year={2025},
url={https://openreview.net/forum?id=DKkQtRMowq}
}

@inproceedings{bukharin-etal-2024-data,
    title = "Data Diversity Matters for Robust Instruction Tuning",
    author = "Bukharin, Alexander  and
      Li, Shiyang  and
      Wang, Zhengyang  and
      Yang, Jingfeng  and
      Yin, Bing  and
      Li, Xian  and
      Zhang, Chao  and
      Zhao, Tuo  and
      Jiang, Haoming",
    editor = "Al-Onaizan, Yaser  and
      Bansal, Mohit  and
      Chen, Yun-Nung",
    booktitle = "Findings of the Association for Computational Linguistics: EMNLP 2024",
    month = nov,
    year = "2024",
    address = "Miami, Florida, USA",
    publisher = "Association for Computational Linguistics",
    url = "https://aclanthology.org/2024.findings-emnlp.195/",
    doi = "10.18653/v1/2024.findings-emnlp.195",
    pages = "3411--3425",
}

@article{zhao2025method,
  title={A method for improving multilingual quality and diversity of instruction fine-tuning datasets},
  author={Zhao, Chunguang and Liu, Yilun and Zeng, Pufan and Luo, Yuanchang and Tao, Shimin and He, Minggui and Meng, Weibin and Xu, Song and Chen, Ziang and Liu, Chen and others},
  journal={arXiv preprint arXiv:2509.15549},
  year={2025}
}

@inproceedings{joshi-etal-2020-state,
    title = "The State and Fate of Linguistic Diversity and Inclusion in the {NLP} World",
    author = "Joshi, Pratik  and
      Santy, Sebastin  and
      Budhiraja, Amar  and
      Bali, Kalika  and
      Choudhury, Monojit",
    editor = "Jurafsky, Dan  and
      Chai, Joyce  and
      Schluter, Natalie  and
      Tetreault, Joel",
    booktitle = "Proceedings of the 58th Annual Meeting of the Association for Computational Linguistics",
    month = jul,
    year = "2020",
    address = "Online",
    publisher = "Association for Computational Linguistics",
    url = "https://aclanthology.org/2020.acl-main.560/",
    doi = "10.18653/v1/2020.acl-main.560",
    pages = "6282--6293",
}

@inproceedings{moore-lewis-2010-intelligent,
    title = "Intelligent Selection of Language Model Training Data",
    author = "Moore, Robert C.  and
      Lewis, William",
    editor = "Haji{\v{c}}, Jan  and
      Carberry, Sandra  and
      Clark, Stephen  and
      Nivre, Joakim",
    booktitle = "Proceedings of the {ACL} 2010 Conference Short Papers",
    month = jul,
    year = "2010",
    address = "Uppsala, Sweden",
    publisher = "Association for Computational Linguistics",
    url = "https://aclanthology.org/P10-2041/",
    pages = "220--224"
}

@inproceedings{10.1145/1553374.1553380,
author = {Bengio, Yoshua and Louradour, J{\'e}r{\^o}me and Collobert, Ronan and Weston, Jason},
title = {Curriculum learning},
year = {2009},
isbn = {9781605585161},
publisher = {Association for Computing Machinery},
address = {New York, NY, USA},
url = {https://doi.org/10.1145/1553374.1553380},
doi = {10.1145/1553374.1553380},
booktitle = {Proceedings of the 26th Annual International Conference on Machine Learning},
pages = {41–48},
numpages = {8},
location = {Montreal, Quebec, Canada},
series = {ICML '09}
}

@inproceedings{platanios-etal-2019-competence,
    title = "Competence-based Curriculum Learning for Neural Machine Translation",
    author = "Platanios, Emmanouil Antonios  and
      Stretcu, Otilia  and
      Neubig, Graham  and
      Poczos, Barnabas  and
      Mitchell, Tom",
    editor = "Burstein, Jill  and
      Doran, Christy  and
      Solorio, Thamar",
    booktitle = "Proceedings of the 2019 Conference of the {N}orth {A}merican Chapter of the {A}ssociation for {C}omputational {L}inguistics: Human Language Technologies, Volume 1 (Long and Short Papers)",
    month = jun,
    year = "2019",
    address = "Minneapolis, Minnesota",
    publisher = "Association for Computational Linguistics",
    url = "https://aclanthology.org/N19-1119/",
    doi = "10.18653/v1/N19-1119",
    pages = "1162--1172",
}

@inproceedings{swayamdipta-etal-2020-dataset,
    title = "Dataset Cartography: Mapping and Diagnosing Datasets with Training Dynamics",
    author = "Swayamdipta, Swabha  and
      Schwartz, Roy  and
      Lourie, Nicholas  and
      Wang, Yizhong  and
      Hajishirzi, Hannaneh  and
      Smith, Noah A.  and
      Choi, Yejin",
    editor = "Webber, Bonnie  and
      Cohn, Trevor  and
      He, Yulan  and
      Liu, Yang",
    booktitle = "Proceedings of the 2020 Conference on Empirical Methods in Natural Language Processing ({EMNLP})",
    month = nov,
    year = "2020",
    address = "Online",
    publisher = "Association for Computational Linguistics",
    url = "https://aclanthology.org/2020.emnlp-main.746/",
    doi = "10.18653/v1/2020.emnlp-main.746",
    pages = "9275--9293",
}

@misc{peter2025mindgapnottranslation,
      title={Mind the Gap... or Not? How Translation Errors and Evaluation Details Skew Multilingual Results}, 
      author={Jan-Thorsten Peter and David Vilar and Tobias Domhan and Dan Malkin and Markus Freitag},
      year={2025},
      eprint={2511.05162},
      archivePrefix={arXiv},
      primaryClass={cs.CL},
      url={https://arxiv.org/abs/2511.05162}, 
}

@misc{shi2022languagemodelsmultilingualchainofthought,
      title={Language Models are Multilingual Chain-of-Thought Reasoners}, 
      author={Freda Shi and Mirac Suzgun and Markus Freitag and Xuezhi Wang and Suraj Srivats and Soroush Vosoughi and Hyung Won Chung and Yi Tay and Sebastian Ruder and Denny Zhou and Dipanjan Das and Jason Wei},
      year={2022},
      eprint={2210.03057},
      archivePrefix={arXiv},
      primaryClass={cs.CL},
      url={https://arxiv.org/abs/2210.03057}, 
}

@misc{cobbe2021trainingverifierssolvemath,
      title={Training Verifiers to Solve Math Word Problems}, 
      author={Karl Cobbe and Vineet Kosaraju and Mohammad Bavarian and Mark Chen and Heewoo Jun and Lukasz Kaiser and Matthias Plappert and Jerry Tworek and Jacob Hilton and Reiichiro Nakano and Christopher Hesse and John Schulman},
      year={2021},
      eprint={2110.14168},
      archivePrefix={arXiv},
      primaryClass={cs.LG},
      url={https://arxiv.org/abs/2110.14168}, 
}

@inproceedings{koehn-2004-statistical,
    title = "Statistical Significance Tests for Machine Translation Evaluation",
    author = "Koehn, Philipp",
    editor = "Lin, Dekang  and
      Wu, Dekai",
    booktitle = "Proceedings of the 2004 Conference on Empirical Methods in Natural Language Processing",
    month = jul,
    year = "2004",
    address = "Barcelona, Spain",
    publisher = "Association for Computational Linguistics",
    url = "https://aclanthology.org/W04-3250/",
    pages = "388--395"
}
\clearpage
\appendix

\section{Additional Related Work}
\label{sec:additional-related}

\paragraph{Data Selection for Instruction Tuning}
Our work is related to prior literature on data selection for instruction-formatted training data. Most prior work focuses on English instruction-formatted data and general instruction-following settings. \citet{zhou2023lima} demonstrates that training on a small set of carefully curated instruction data can yield strong instruction-following performance. Subsequent work has proposed automatic data selection frameworks that prioritize training examples according to desirable characteristics. One line of research studies how to estimate data quality and prioritize high-quality instruction data \citep{chen2024alpagasus, cao2024instruction}. Other work incorporates complementary dimensions such as diversity \citep{Du2023MoDSMD, liu2024what, bukharin-etal-2024-data, pang2025improving, chen-etal-2025-mig}, or difficulty \citep{li-etal-2024-quantity, 10.24963/ijcai.2025/928}. Prior work has explored loss-based data selection strategies that prioritize informative or learnable training instances \citep{Loshchilov2015OnlineBS, mindermann2022prioritized, zhou-etal-2025-davir}. Another line of work leverages gradient information to select examples that are most relevant to a small set of representative instances \citep{xia2024less}. Our work also studies the data selection problem, focusing on two characteristics of training data: quality and difficulty. However, we consider a different setting: selecting translated data for multilingual training on span-extraction tasks, which requires different approaches for assessing these characteristics. In contrast to prior instruction-tuning settings, assessing the quality of translated span-extraction data requires verifying both translation fidelity and the correctness of cross-lingual span alignment. Moreover, unlike prior work that studies the intrinsic difficulty of instruction data, we study cross-lingual difficulty in multilingual training, focusing on the additional learning signal provided by translated examples beyond the corresponding English data.

\paragraph{Multilingual Data Selection}
There have been efforts to study the instruction data selection in the multilingual setting. \citet{zhao2025method} selects the multilingual data based on the quality and diversity dimensions. Different from our work, \citet{zhao2025method} assumes access to curated multilingual data to train a scoring model to assess the data quality, whereas our setting assumes only English supervision during training and relies on translated data without target-language annotations. Finally, \citet{li-etal-2026-congrad} study multilingual data selection in the context of preference alignment, proposing a gradient-based method to mitigate negative interference during multilingual training. Unlike our work, their setting focuses on preference optimization rather than supervised fine-tuning.

\paragraph{Loss-Based Difficulty and Training Dynamics}
More broadly, using the training loss to estimate the difficulty or informativeness of training data has a long history in the literature. \citet{moore-lewis-2010-intelligent} use the difference in cross-entropy to select training data for language models. Curriculum learning \citep{10.1145/1553374.1553380, platanios-etal-2019-competence} studies how to organize training examples according to their difficulty, and \citet{swayamdipta-etal-2020-dataset} use training dynamics based on per-instance loss to characterize examples with different learning behaviors. While these works address different problems from ours, they share the general idea of using model loss to characterize training examples.

\paragraph{Instruction-Based Formulations for Extraction Tasks}

Several studies have extended instruction tuning to extraction tasks by reformulating them as instruction-following problems and fine-tuning LLMs accordingly \citep{wang2023instructuie, sainz2024gollie, mirza-etal-2024-illuminer}. Some work further applies this approach to multilingual settings, particularly English-Chinese scenarios \citep{xiao2023yayi, gui-etal-2024-iepile, zuo-etal-2025-knowcoder}. More recently, \citet{chen-etal-2025-translation} extended instruction tuning to extraction tasks across 36 languages, including many low-resource ones. However, prior work mainly focuses on traditional extraction tasks such as NER and event extraction, with less attention to emerging tasks. Our work builds on these formulations to study translated data selection for multilingual extraction across diverse tasks.

\section{Additional Details and Results for Data Selection Experiments}
\label{sec:app_selection_exp_details}

In this section, we provide more details about the experiments conducted in \S \ref{sec:data-filtering}.

\subsection{Target languages in the experiments}

We translate the English datasets to the following target languages: Arabic, Chinese, German, French, Italian, Spanish, Portuguese, Persian, Czech, Russian, Bulgarian, Bengali, Gujarati, Hindi, Kannada, Malayalam, Marathi, Punjabi, Tamil, and Telugu.

\subsection{Dataset}Table \ref{tab:license} provides details about the license and languages for each test dataset. For the English training data, we sample 1,500 examples each from the MultiSpanQA and PsiloQA datasets, and 1,000 examples from each of the remaining 7 English datasets, yielding a total of 10,000 training examples. For MultiCoNER-v2 \citep{fetahu-etal-2023-multiconer}, whose test sets are very large, we evaluate on 2,000 examples per language, which enables efficient evaluation while providing reliable performance estimates. All other test sets are used in full.

\subsection{Instruction tuning prompts}
\label{sec:it-prompt}

Details about the instruction tuning prompts are illustrated in Figures \ref{fig:ner-prompt}, \ref{fig:re-prompt}, \ref{fig:sf-prompt}, \ref{fig:hate-prompt}, \ref{fig:tbo-prompt}, \ref{fig:qa-prompt}, \ref{fig:hallucination-prompt}.

\subsection{Experimental setup}
\label{sec:app_exp}
\paragraph{Fine-tuning} We fine-tune the instruction-tuned variants of the Gemma-3 models at four scales: 1B, 4B, 12B, and 27B. Fine-tuning is performed using the Unsloth library. Specifically, we use the Unsloth-optimized checkpoints of the models\footnote{unsloth/gemma-3-1b-it-unsloth-bnb-4bit, unsloth/gemma-3-4b-it-unsloth-bnb-4bit,\newline unsloth/gemma-3-12b-it-unsloth-bnb-4bit, \newline unsloth/gemma-3-27b-it-unsloth-bnb-4bit}. Parameter-efficient fine-tuning is conducted using QLoRA applied to all linear layers. The LoRA configuration uses rank $r = 32$ and scaling factor $\alpha = 32$. Training is performed with a learning rate of 2e-4, number of training epochs of 2, batch size of 8, and gradient accumulation of 2 steps. We employ a linear learning-rate scheduler with a warm-up ratio of 0.1. We use 1 A40 GPU 48GB to fine-tune the models. Finally, performing 1,000 updates for 1B, 4B, 12B, and 27B models takes 1.1, 3.1, 5.4, 17.7 GPU hours, respectively. For experiments in Figure \ref{fig:multitask-results}, Quality and Quality-Difficulty are trained with three random seeds per configuration, and Random results are averaged over three independently sampled datasets to account for sampling variance. For experiments involving fine-tuning Gemma-3-1B/12B/27B, we train the model with a single random seed.

\begin{figure*}[t]
    \centering
    \includegraphics[width=\linewidth]{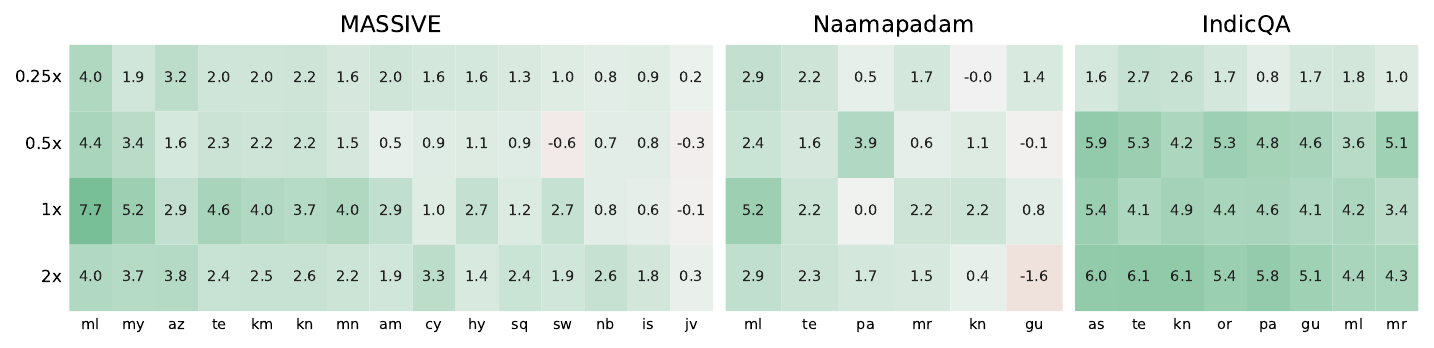}
    \caption{Performance gap in F1 (\%) between two selection strategies, which are Quality-Difficulty and Quality, in low-resource languages across three datasets. The x-axis represents languages, while the y-axis denotes the translated data size as a multiple ($\times$) of the English training data size, with the English data size held constant. Results are averaged over three random seeds. Green cells indicate superior performance by Quality-Difficulty. Quality-Difficulty outperforms Quality selection on most settings, especially in IndicQA.}
    \label{fig:low_resource_comparison}
\end{figure*}

\paragraph{Choosing hyperparameters for the Quality-Difficulty function}

The Quality-Difficulty function, which is defined in Equation \ref{eq:quality-difficulty}, contains two hyperparameters, $\tau$ and $\sigma$. We set $\tau = 0.4$ and $\sigma = 0.7$ based on a preliminary sweep over $\tau \in \{0.2, 0.4, 0.6\}$ and $\sigma \in \{0.3, 0.5, 0.7\}$ on the validation set, which follows the standard cross-lingual setting in prior work (Chen et al., 2023), where only source-language data is available during training. The English validation set contains 1,000 examples sampled from the nine English datasets listed in Table \ref{tab:dataset}. We keep these values fixed across all experiments and do not tune them on the multilingual test sets.

\paragraph{Inference} We use the vLLM library for efficient inference. For Gemma-3 models, we follow its recommended sampling settings: temperature of 1.0, top-k of 64, top-p of 0.95, and min-p of 0.


\begin{table*}[t]
    \centering
    \setlength{\tabcolsep}{3pt} 
    \footnotesize
    \begin{tabular}{lccccccccc}
    \toprule
    Methods
    & \makecell{\footnotesize IndicQA}
    & \makecell{\footnotesize RED\textsuperscript{FM}}
    & \makecell{\footnotesize MASSIVE}
    & \makecell{\footnotesize MultiCoNER}
    & \makecell{\footnotesize E3C}
    & \makecell{\footnotesize Naamapadam}
    & \makecell{\footnotesize Mu-\\SHROOM}
    & \makecell{\footnotesize Hate\\Speech}
    & \makecell{\footnotesize AVG} \\
    
    \midrule
    Difficulty & 18.1 & 11.2 & 23.2 & 30.1 & 40.6 & 47.6 & 30.3 & 20.7 & 27.7 \\
    Linear     & 22.7 & 11.3 & 25.1 & 29.5 & 38.6 & 49.1 & 33.9 & 21.3 & 28.9 \\
    Threshold  & 39.1 & 17.7 & 38.4 & 42.8 & 51.8 & 60.9 & 48.2 & 32.6 & \textbf{41.4} \\
    Gaussian   & 39.2 & 17.7 & 38.2 & 40.8 & 52.5 & 58.8 & 51.9 & 32.4 & \textbf{41.4} \\
    \bottomrule
    \end{tabular}
    \caption{Performance of Gemma-3-4B-IT across benchmarks using different difficulty-based data selection methods. The model is fine-tuned on a 1:1 ratio of English and translated data, and all results are reported from a single random seed. Threshold denotes Hard-Threshold method. Overall, prioritizing high-difficulty examples (\textit{Difficulty} and \textit{Linear}) leads to lower performance. In contrast, \textit{Threshold} and \textit{Gaussian}, which select examples within a target difficulty range, achieve the same average performance. }
    \label{tab:function_ablation}
\end{table*}

\subsection{Additional results and discussions}
\label{sec:app_additional_results}

\paragraph{Statistical Significance of Quality-Difficulty Improvements} We conducted paired bootstrap resampling (N=2000) for each task–language pair using the 1$\times$ configuration (72 evaluations in total). In each bootstrap iteration, the same resampled test examples are used for both methods and all three random seeds, and the scores are averaged over seeds before computing the difference. Quality-Difficulty outperforms Quality-only in 68/72 cases (94.4\% win rate), and a binomial sign test shows that this directional advantage is statistically significant (p \textless 0.001). Furthermore, the 95\% confidence intervals of the performance differences (Quality-Difficulty vs. Quality-only) are strictly positive in 51 cases, while only 1 case is strictly negative (MultiCoNER, Spanish).  The improvements are most consistent on lower-resource languages, where Quality-Difficulty is significantly better in 24 of 29 pairs, whereas most of the inconclusive pairs (14 of 20) occur on datasets with small test sets (Mu-SHROOM and RED\textsuperscript{FM}) or on higher-resource languages. Overall, these results show a consistent advantage of Quality-Difficulty over Quality-only.



\paragraph{Comparison on low-resource languages} 

We investigate whether the Quality-Difficulty selection method provides benefits in low-resource scenarios. To this end, we compare the performance gap between Quality-Difficulty and the Quality-only baseline across all low-resource languages in the multilingual test sets (Table~\ref{tab:license}). We classify the language as lower, mid or higher resource according to the taxonomy classes introduced by \citet{joshi-etal-2020-state}, where the lower-resource category includes languages from classes 0, 1, and 2.

Figure~\ref{fig:low_resource_comparison} presents the F1 performance gap between Quality-Difficulty and Quality across the MASSIVE, Naamapadam, and IndicQA datasets under varying translated data sizes. We observe that Quality-Difficulty outperforms Quality selection on most settings, and the gains are most pronounced in IndicQA.

\paragraph{Gaussian Weighting vs. Alternative Difficulty Integration Strategies}

In Eq.~\ref{eq:quality-difficulty}, we employ a \textbf{Gaussian weighting} (\textit{Gaussian}) to incorporate difficulty into the scoring function $S$. In this section, we investigate alternative formulations for integrating difficulty into the scoring process.

The first baseline replaces the Gaussian weighting with a hard-threshold mechanism that filters out translated instances whose difficulty scores fall outside a window of width $2\sigma$ centered at the target difficulty $\tau$. We refer to this approach as \textbf{Hard-Threshold} (\textit{Threshold}), which is defined as:

\begin{equation}
    \label{eq:quality-difficulty-hard}
    \begin{split}
    S_{\mathrm{hard}}(\bar{x}_i, \bar{y}_i)
    = q(\bar{x}_i, \bar{y}_i)
    \times \mathbf{1}_{\left|
    d(\bar{x}_i, \bar{y}_i)
    -\tau
    \right| \le \sigma}
    \end{split}
\end{equation}
where $\mathbf{1}$ denotes the indicator function. In
practice, we use the percentile ranks of $q$ and $d$. We set $\tau$ as 0.4, the same as the value used in our main experiment for the Gaussian weighting approach. For $\sigma$, we experiment with the value of 0.3.

The second baseline replaces the Gaussian-based difficulty weighting with a linear weighting scheme that directly favors more difficult instances. We refer to this approach as \textbf{Linear Weighting} (\textit{Linear}), which is defined as:

\begin{equation}
    \label{eq:quality-difficulty-monotonic}
    \begin{split}
    S_{\mathrm{linear}}(\bar{x}_i, \bar{y}_i)
    = q(\bar{x}_i, \bar{y}_i)
    \times \! d(\bar{x}_i, \bar{y}_i)
    \end{split}
\end{equation}

We follow the same setup as the experiments in \S\ref{sec:data-filtering} to compare the three weighting functions for data selection. Table \ref{tab:function_ablation} compares four data selection strategies: Linear Weighting, Hard-Threshold, Quality-Difficulty (Gaussian), and Difficulty, which selects examples based solely on their difficulty scores. The results show that prioritizing high-difficulty examples (i.e., \textit{Difficulty} and \textit{Linear Weighting}) leads to lower overall performance. In contrast, Gaussian and Hard-Threshold share the same underlying principle of selecting examples within a target difficulty range and achieve identical average performance.

\paragraph{Experiment with larger model} We additionally fine-tuned Gemma-3-27B at the 1$\times$ ratio of the translated data (10k instances) selected by the Quality-Difficulty method. Table \ref{tab:gemma3-27b} shows the average score (in \%) over 8 test datasets, comparing few-shot prompting and the fine-tuned versions of three model sizes of the Gemma-3 family: 4B, 12B, and 27B. Due to computational constraints, we fine-tune the models and report the results with a single random seed. From the table, we can see that given the same data size, fine-tuning on the selected translated data still improves over the few-shot prompting baseline across all model sizes, including the 27B model (+9.2 points).

\begin{table}[h]
    \centering
    \small
    \resizebox{0.97\linewidth}{!}{%
    {\renewcommand{\arraystretch}{1}
    \begin{tabular}{lccc}
    \toprule
    \textbf{Model} & \textbf{Few-shot} & \textbf{SFT} & \textbf{$\Delta$} \\
    \midrule
    Gemma-3-4B  &   24.8  & 41.4    &   +16.6 \\
    Gemma-3-12B &   34.4  & 46.6    &   +12.2 \\
    Gemma-3-27B &   38.3  & 47.5    &   +9.2 \\
    \bottomrule
    \end{tabular}
    }}
    \caption{Average score (in \%) over 8 test datasets, comparing few-shot prompting and the fine-tuned versions of three model sizes of the Gemma-3 family: 4B, 12B, and 27B. $\Delta$: improvement over the few-shot prompting. All results are reported from a single random seed.}
    \label{tab:gemma3-27b}
\end{table}

\begin{figure*}[t]
    \centering
    \includegraphics[width=\linewidth]{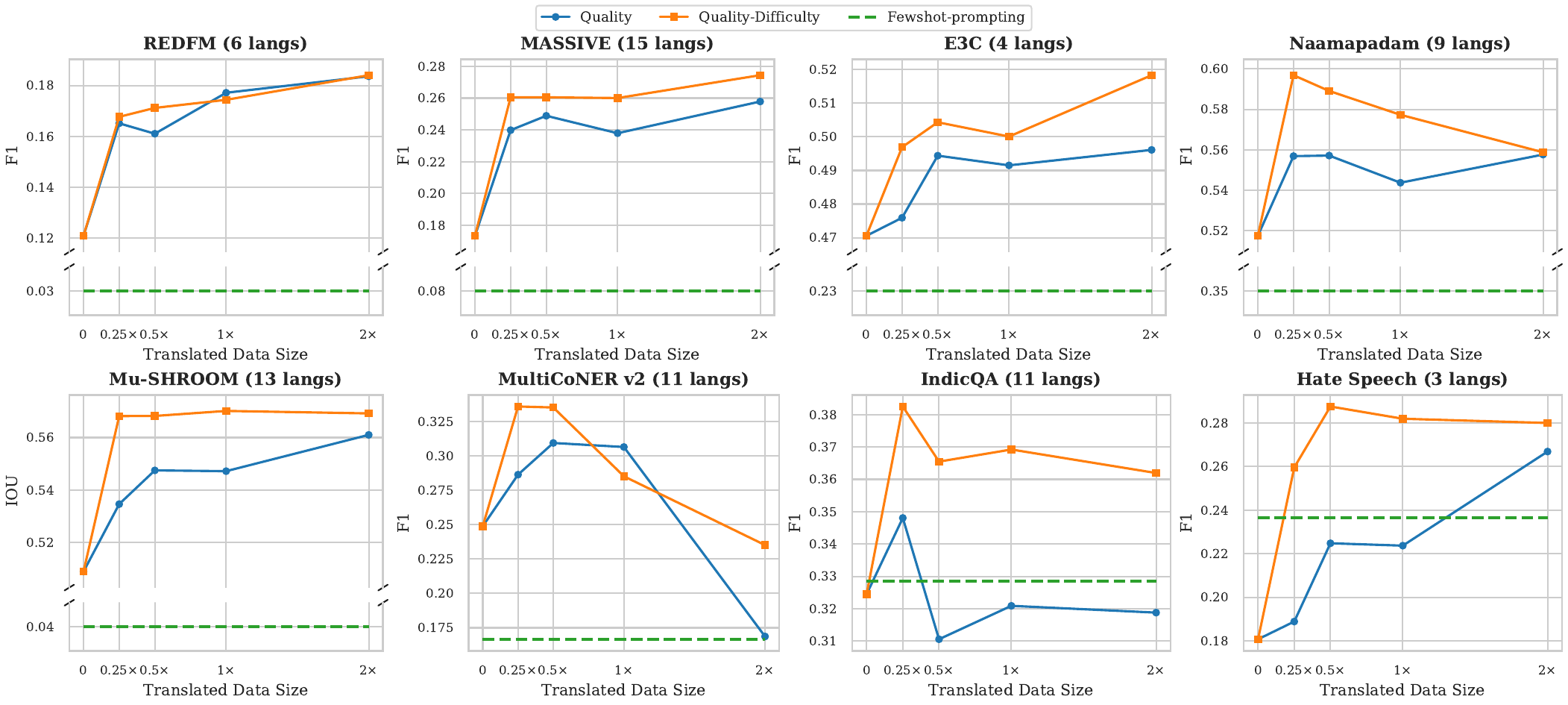}
    \caption{Few-shot prompting and cross-lingual fine-tuning performance of Llama-3.2-3B-Instruct under two data selection approaches across benchmarks. The x-axis shows the translated data size as a multiple ($\times$) of the English training data size, with the English data size held constant. For each benchmark, results are averaged across all non-English languages. Adding translated data improves over English-only fine-tuning and few-shot prompting on most benchmarks, and Quality-Difficulty outperforms Quality-only on 7 of the 8 datasets and performs comparably on RED\textsuperscript{FM}.}
    \label{fig:llama3.2}
\end{figure*}

\paragraph{Experiments with a model from another family} We follow the setup of the data selection experiments in \S \ref{sec:data-filtering} but changing the fine-tuning model to Llama-3.2-3B-Instruct \footnote{\url{https://huggingface.co/meta-llama/Llama-3.2-3B-Instruct}} \citep{grattafiori2024llama}. Figure \ref{fig:llama3.2} shows that fine-tuning on translated data remains helpful: with an appropriate amount of translated data, fine-tuned models with either selection method outperform the few-shot prompting baseline on most datasets. Between the two translated data selection methods, Quality-Difficulty reaches better performance than Quality on 7 datasets, while being comparable on RED\textsuperscript{FM}. Moreover, both Quality and Quality-Difficulty achieve their best average performance at the 0.5$\times$ ratio. At this ratio, Quality-Difficulty outperforms Quality in 62 of the 72 task–language pairs. Specifically, Quality-Difficulty achieves better performance in 26 of the 29 pairs involving lower-resource languages and in 20 of the 23 pairs involving languages unseen during fine-tuning.

\paragraph{Cost comparison} Table \ref{tab:cost_comparison} shows the average performance (in \%) over 8 test datasets of each selection method (Quality and Quality-Difficulty), and the GPU-hours (GPU-h) required for training and for preparing the selection, at different amounts of translated data. The performance is averaged over three random seeds. The one-time data preparation includes translation, XCOMET, and LLM-judge scoring, which are shared by both methods, while Quality-Difficulty additionally requires fine-tuning the English model and computing the loss of the translated data. From the table, we see that Quality-Difficulty adds about 26.1 GPU-h, which is around 13.6\% more in the one-time data preparation, and provides a gain of 2.2 to 2.6 points across data budgets. For the same-performance comparison, Quality requires training with the 2$\times$ ratio (20k translated instances), but its average performance is still lower than that of Quality-Difficulty selecting only the 0.25$\times$ (2.5k translated instances), which also reduces the training cost from 11.7 to 4.9 GPU-h per run. Therefore, although Quality-Difficulty requires additional data preparation, it brings consistent performance gains and requires less translated data for training.

\begin{table}
    \centering
    \small
    \footnotesize
    \setlength{\tabcolsep}{2pt}
    \begin{tabular}{lcccc}
    \toprule
    Ratio
    & GPU-h
    & Quality
    & QD
    & $\Delta$ \\
    \midrule
    0.25$\times$ & 4.9  & $36.9 \pm 0.2$ & $39.2 \pm 0.3$ & $+2.3$ \\
    0.5$\times$     & 5.9  & $37.7 \pm 0.4$ & $40.3 \pm 0.5$ & $+2.6$ \\
    1$\times$      & 7.8  & $38.3 \pm 0.9$ & $40.9 \pm 0.5$ & $+2.6$ \\
    2$\times$     & 11.7 & $38.8 \pm 0.6$ & $41.0 \pm 0.6$ & $+2.2$ \\
    \midrule
    \multicolumn{2}{l}{\makecell[l]{One-time data\\preparation (GPU-h)}}
    & 192.3 & 218.4 & $+26.1$ \\
    \bottomrule
    \end{tabular}
    \caption{Cost and performance comparison between Quality and Quality-Difficulty selection method. Ratio denotes the translated data size as a multiple ($\times$) of the English training data size. GPU-h denotes the GPU hours. QD denotes the Quality-Difficulty. Performance of Quality and QD are averaged over three random seeds. The values in the Quality and QD columns are the average performance (in \%) over 8 test datasets.}
    \label{tab:cost_comparison}
\end{table}

\paragraph{Comparison with other data selection method} We compare Quality-Difficulty with D\textsubscript{3} \citep{10.24963/ijcai.2025/928}, a data selection method that jointly considers diversity, difficulty, and dependability. For a fair comparison, we use the same English-only model as the seed model and Gemma-3-27B-IT as the teacher model for D\textsubscript{3}, and follow the same per-task, per-language data selection setup. After data selection, we fine-tune Gemma-3-4B-IT on a 1:1 mixture of English and translated data and evaluate it on the same eight test datasets. We conduct the experiments with three random seeds.

The average scores (\%) across the eight test datasets averaged over three seeds are $32.1 \pm 0.9$ for D\textsubscript{3}, $27.6 \pm 0.5$ for the difficulty-only selection strategy, and $40.9 \pm 0.5$ for Quality-Difficulty. D\textsubscript{3}'s performance is notably lower than Quality-Difficulty. We attribute this gap, in part, to the label distribution of the examples selected by D3, which differs substantially from that of the original data. For instance, in HateXplain, 43\% of the English training examples have no labels, whereas only 3\% of the examples selected by D3 from the translation of this data have no labels. This imbalance is also reflected in the model's predictions: for test instances without labels, D\textsubscript{3}'s model produces an empty output for only 47\% of them, compared with 74\% for Quality-Difficulty, and the gap is largest on the hate speech datasets (43\% vs. 81\%).

In contrast, the difficulty-only strategy disproportionately selects no-label examples in some tasks (e.g., 97\% of the examples it selects from TBO have no labels, compared with 19\% in the English training data). We identify two factors that may explain this. First, in extraction tasks, the expected output for an instance without any labels is an empty list. Such instances can therefore achieve perfect label transfer accuracy. Second, our difficulty score is defined as the mean loss per token. When the seed model predicts label spans for a no-label example, the resulting loss is distributed over only a few output tokens, leading to a high mean loss. In contrast, prediction errors on other examples are averaged over more tokens, resulting in lower mean loss scores. Consequently, when no-label examples are relatively rare in the original data, they can become disproportionately represented among the selected high-loss examples. In contrast to D\textsubscript{3} and the difficulty-only strategy, which assign higher priority to increasingly difficult examples, our method down-weights examples with extremely high difficulty scores, which may correspond to outliers.

\paragraph{Extension beyond extraction tasks} Beyond extraction tasks, we also apply Quality-Difficulty to multilingual math reasoning: We use the GSM8K \citep{cobbe2021trainingverifierssolvemath} training set as our source of training data, and MGSM-Rev2 \citep{shi2022languagemodelsmultilingualchainofthought, peter2025mindgapnottranslation} as our test set. We split the GSM8K training set into training and development sets at a 9:1 ratio. We then translate the English training data into 10 languages, including Spanish, French, German, Russian, Chinese, Japanese, Thai, Swahili, Bengali, Telugu. They are the 10 languages covered by MGSM-Rev2 dataset. We use Gemma-3-27B-IT to generate English reasoning traces and subsequently translate both the mathematical questions and their corresponding reasoning traces into the target languages. We measure the quality with XCOMET-XXL. Difficulty is one minus the accuracy over 8 samples of Gemma-3-4B-IT fine-tuned on the English data only. We fine-tune Gemma-3-4B-IT, and evaluate on MGSM-Rev2. Table \ref{tab:gsm8k} reports the average accuracy (in \%) over the 10 languages. We vary the amount of translated data relative to the English data (1$\times$ means using 6.7k translated instances, the same as the amount of English data). At the 4$\times$ ratio, we run three random seeds and report the mean and standard deviation. From the table, we see that, in this setting, translation quality alone is a weak indicator of training usefulness, as Quality falls below Random. Incorporating difficulty helps substantially: Quality-Difficulty outperforms Quality at all data budgets (by 1.8 to 2.9 points) and achieves the best result at 4$\times$. 

\begin{table}
    \centering
    \begin{tabular}{lcccc}
    \toprule
    Selection & 0.5$\times$ & 1$\times$ & 2$\times$ & 4$\times$ \\
    \midrule
    Random             & 66.4 & 68.3 & 69.4 & $70.5 \pm 0.7$ \\
    Quality            & 64.4 & 65.3 & 67.4 & $69.8 \pm 0.6$ \\
    QD                 & 66.6 & 68.2 & 69.2 & $71.7 \pm 0.9$ \\
    \bottomrule
    \end{tabular}
    \caption{Accuracy (\%) of Gemma-3-4B-IT on the MGSM-Rev2 dataset under different data selection methods. QD denotes the Quality-Difficulty method. Results at the 4$\times$ ratio are averaged over three random seeds and reported with standard deviations.}
    \label{tab:gsm8k}
\end{table}


\section{Details about the Correlation study}
\label{sec:correlation-app}

In this section, we provide more details about the experiments conducted in \S \ref{sec:correlation}.

\subsection{Translated data Construction} To create different translated versions of each English dataset on a target language, we leverage the following LLMs to do the translation: Gemma-3 (4B, 12B, 27B) and Qwen-3 (8B, 14B, 30B-A3B-Instruct-2507). We also employ two label projection methods per model: \textit{Mark-then-translate} \citep{chen-etal-2023-frustratingly} and \textit{CLaP} \citep{parekh-etal-2024-contextual}. This process yields 12 translated datasets for each task-language pair.

\subsection{Experimental setup} For E3C and MASSIVE, we fine-tune Gemma-3-270M-IT with a learning rate of 1e-5, an effective batch size of 16, and a maximum of 500 training steps for E3C and 5,000 for MASSIVE. For RED\textsuperscript{FM}, we fine-tune Gemma-3-270M-IT with a learning rate of 3e-5, a maximum of 2000 steps, an effective batch size of 16. All models are fine-tuned on a single A40 GPU with 48GB of memory. The GPU hours for training a model in E3C, MASSIVE and RED\textsuperscript{FM} are 0.1, 1.4, and 1.2, respectively. For each task-language pair, we fine-tune separate models on each of the 12 translated datasets. For each translated dataset, we fine-tune the model 3 times using different random seeds and consider the average as the model's final performance.

\subsection{Comparison of label projection methods}

We compare the effect of two label projection methods, CLaP and Mark-then-translate, on the performance of Gemma-3-270M-IT after being fine-tuned on the translated data generated by each method, using either Gemma-3-27B-IT or Qwen-3-30B-A3B-Instruct-2507 as the translation model. Table \ref{tab:label_projection} reports the results averaged over the target languages of each dataset and three random seeds. From the table, we see that neither projection method is consistently better: Mark-then-translate performs better on RED\textsuperscript{FM} and E3C, while CLaP performs better on MASSIVE. This suggests that label projection errors cannot be avoided by choosing a single projection method in advance.

\begin{table}
    \centering
    \small
    \setlength{\tabcolsep}{2.5pt}
    \renewcommand{\arraystretch}{0.9}
    \begin{tabular}{lcccc}
    \toprule
    & \multicolumn{2}{c}{MT=Gemma-3-27B}
    & \multicolumn{2}{c}{Qwen-3-30B} \\
    \cmidrule(lr){2-3} \cmidrule(lr){4-5}
    Dataset & Marker & CLaP & Marker & CLaP \\
    \midrule
    RED$^{\mathrm{FM}}$ (6) & \textbf{11.8} & 10.2 & \textbf{12.8} & 11.7 \\
    MASSIVE (5) & 34.4 & \textbf{36.4} & 32.4 & \textbf{34.1} \\
    E3C (4) & \textbf{26.0} & 21.3 & \textbf{23.9} & 22.8 \\
    \bottomrule
    \end{tabular}
    \caption{F1 (\%) of models fine-tuned on data translated with two label projection methods. Marker denotes Mark-then-translate. The performance is averaged over the target languages of each dataset and three random seeds. The better projection method for each dataset and translation model is in bold.}
    \label{tab:label_projection}
\end{table}

\begin{table*}[t]
    \centering
    \small
    \resizebox{0.97\linewidth}{!}{%
    {\renewcommand{\arraystretch}{1}
    \begin{tabular}{lccp{0.4\linewidth}}
        \toprule
        Dataset & License & Eval. & Languages (language codes) \\
         \midrule
         Few-NERD \citep{ding-etal-2021-nerd} & CC BY-SA 4.0 & & English (en) \\
         NCBIDisease \citep{DOGAN20141}	& Unknown & & English (en) \\
         BC5CDR \citep{10.1093/database/baw068}	& Unknown & & English (en) \\
         MultiSpanQA \citep{li-etal-2022-multispanqa} & CC BY-SA 4.0 & & English (en) \\
         TBO \citep{zampieri-etal-2023-target} & Creative Commons & & English (en) \\
         HateXplain \citep{mathew2021hatexplain} & MIT License & & English (en)\\
         PsiloQA \citep{rykov-etal-2025-models} & CC BY 4.0 & & English (en)\\
         RED\textsuperscript{FM}\textsubscript{En} \citep{huguet-cabot-etal-2023-red} & CC BY-SA 4.0 & & English (en) \\ 
         MASSIVE\textsubscript{En} \citep{fitzgerald-etal-2023-massive} & CC BY 4.0 &  & English (en) \\
         \midrule
         RED\textsuperscript{FM} \citep{huguet-cabot-etal-2023-red} & CC BY-SA 4.0 & \checkmark & Arabic (ar), Chinese (zh), German (de), French (fr), Italian (it), and Spanish (es)\\ 
         MASSIVE \citep{fitzgerald-etal-2023-massive} & CC BY 4.0 & \checkmark & Amharic (am), Azerbaijani (az), Welsh (cy), Armenian (hy), Icelandic (is), Javanese (jv), Khmer (km), Kannada (kn), Malayalam (ml), Mongolian (mn), Burmese (my), Norwegian (nb), Albanian (sq), Swahili (sw), Telugu (te)\\
         E3C \citep{Magnini2021TheEP}  & CC-BY-4.0 & \checkmark & Spanish (es), Basque (eu), French (fr), Italian (it) \\
         MultiCoNER-v2 \citep{fetahu-etal-2023-multiconer} & CC BY 4.0 & \checkmark & Bengali (bn), Chinese (zh),  Persian (fa), French (fr), German (de),  Hindi (hi), Italian (it), Portuguese (pt), Spanish (es), Swedish (sv), Ukrainian (uk) \\ 
         Naamapadam \citep{mhaske-etal-2023-naamapadam} & CC0 1.0 Universal & \checkmark & Bengali (bn), Gujarati (gu), Hindi (hi), Kannada (kn), Malayalam (ml), Marathi (mr), Punjabi (pa), Tamil (ta), Telugu (te) \\ 
         IndicQA \citep{doddapaneni-etal-2023-towards} & CC BY 4.0 & \checkmark & Assamese (as), Bengali (bn), Gujarati (gu), Hindi (hi), Kannada (kn), Malayalam (ml), Marathi (mr), Odia (or), Punjabi (pa), Tamil (ta), Telugu (te) \\ 
         Mu-SHROOM \citep{vazquez-etal-2025-semeval} & CC BY 4.0 & \checkmark & Arabic (ar), Basque (eu), Catalan (ca), Chinese (zh), Czech (cs), Persian (fa), Finnish (fi), French (fr), German (de), Hindi (hi), Italian (it), Spanish (es), Swedish (sv) \\
         ToxiCN \citep{bai-etal-2025-state} & CC BY-NC 4.0 & \checkmark & Chinese (zh)\\
         KOLD \citep{jeong-etal-2022-kold} & Unknown & \checkmark & Korean (ko) \\
         ViHOS \citep{hoang-etal-2023-vihos} & MIT license & \checkmark & Vietnamese (vi) \\
         \bottomrule
    \end{tabular}
    }}
    \caption{Datasets used in the Instruction Fine-tuning experiments in \S \ref{sec:data-filtering}.}
    \label{tab:license}
\end{table*}

\section{LLM-as-a-judge study}
\label{sec:judge-appendix}

\paragraph{Prompt} The LLM-as-a-judge prompt is illustrated in Fig \ref{fig:judge-prompt}

\paragraph{Human Agreement} We consider three language pairs: English-Chinese, English-Vietnamese, and English-Korean. For each pair, we sample 132 English-translation instances from the span-level extraction tasks listed in Table \ref{tab:all-english-dataset}. These samples contain 664 projected label spans in total. Three annotators who are native speakers of Chinese, Vietnamese, and Korean evaluate whether each label span is transferred correctly. We then compute Cohen's kappa between the annotations produced by Gemma-3-27B-IT and the human annotations. On the span-level annotation, the resulting coefficients for Chinese, Vietnamese, and Korean are 0.54, 0.54, and 0.56, respectively, indicating a moderate level of agreement. This moderate agreement level is also partially due to the low proportion of incorrect label spans (11.9\%). With such imbalanced labels, Cohen’s kappa is low even though the LLM and humans agree on 91.4\% (vi), 88.4\% (zh), and 87.2\% (ko) of the annotated label spans. Moreover, since our selection method prioritizes instances whose label spans are all correct, we also evaluate the judge at the instance level. Among the instances judged as perfect by the LLM, 93.0\% (vi), 91.5\% (zh), and 87.0\% (ko) are also perfect according to humans, and the LLM detects 82.9\% (vi), 80.0\% (zh), and 78.7\% (ko) of the instances that humans mark as having incorrect labels.

Furthermore, despite these errors, the label transfer accuracy measured by the LLM judge correlates moderately to strongly with downstream performance (Table \ref{tab:single_task}), indicating that the judge provides a useful signal for the final results.

\section{Responsible NLP Checklist}

\begin{figure*}
    \centering
    \includegraphics[width=0.98\linewidth]{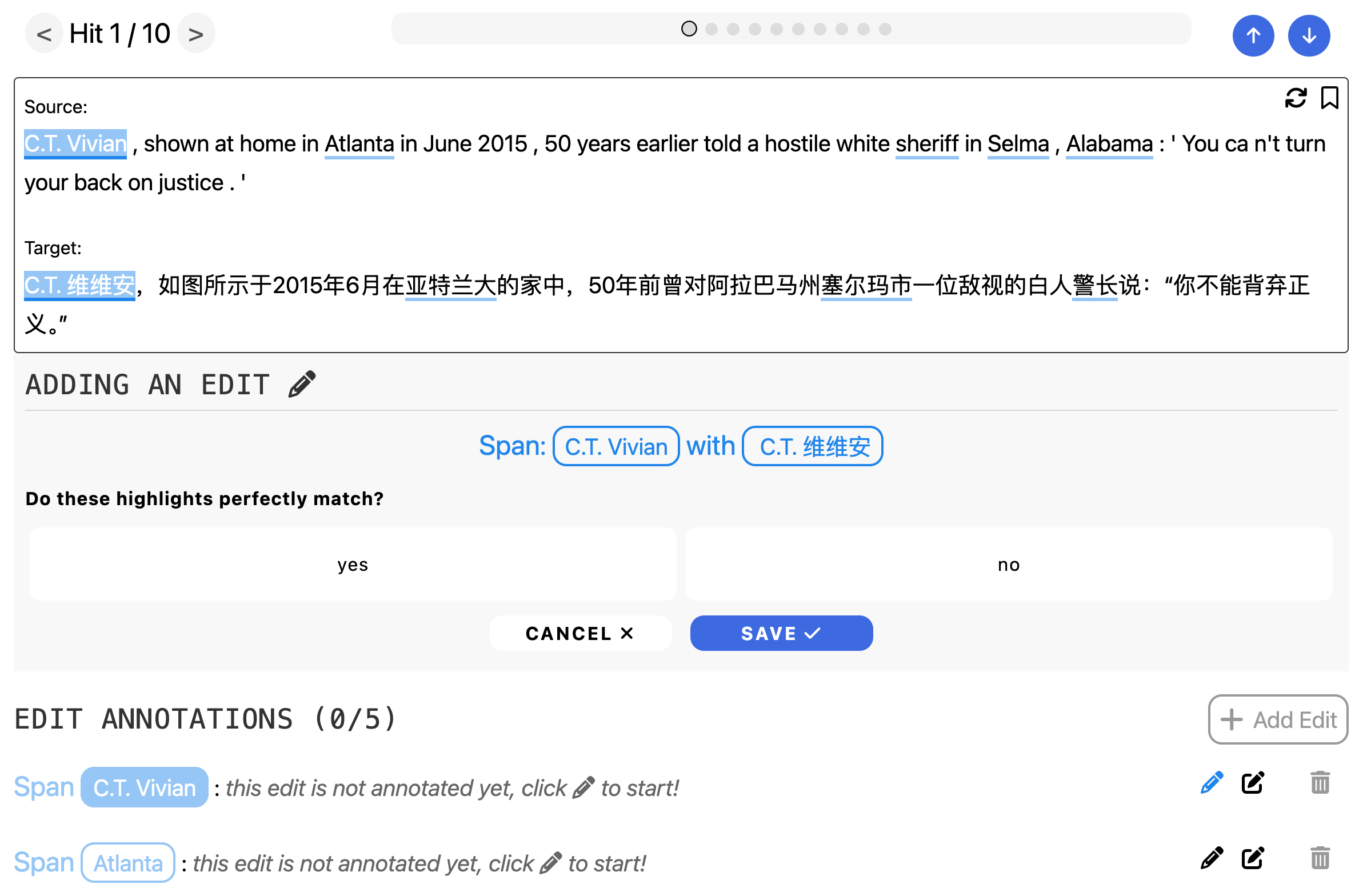}
    \caption{A screenshot of our annotation interface.}
    \label{fig:thresh_boundary}
\end{figure*}

We developed an annotation platform based on Thresh \citep{heineman-etal-2023-thresh}. A screenshot of the platform is shown in Figure~\ref{fig:thresh_boundary}, and the annotation guidelines are presented in Figure~\ref{fig:guidelines}. The annotators were university-level students who are native speakers of the annotated languages. They were compensated at a rate of \$18 per hour, which exceeds the U.S. federal minimum wage. The annotators were informed that the collected annotations would be used for research purposes - evaluating the quality of the translated data.

In this work, the use of artifacts is consistent with their intended purpose. Some datasets used in this work are previously published hate speech and toxicity detection datasets that contain offensive language by design. These datasets are publicly available and widely used for research purposes. We use them only for training and evaluating models for harmful content detection. We do not attempt to identify individuals in the data, and we follow the usage guidelines and ethical considerations described in the original works.

We also acknowledge the use of AI assistant systems for polishing the manuscript and supporting code development.

\begin{figure}[tb]
    \centering
    \begin{tcolorbox}[width=\textwidth,colframe=black,colback=white]
    \begin{lstlisting}[breaklines=true]
Input: You will be given an English source text and its translation into another language (target text). There are some source-target text span pairs highlighted.
(Warning: Some data may contain content that may be offensive or upsetting.)

Task: Your task is to verify each pair of span whether it is a perfect match. You should check if the boundary of the target span is correct:
- Do the source and target spans appear in the same corresponding sentence, and in the same corresponding part within the sentence?
- Does the target span include any extra words?
- Does the target span miss any words?
    \end{lstlisting}
    \end{tcolorbox}
    \caption{Annotation guidelines}
    \label{fig:guidelines}
\end{figure}

\begin{figure*}[t]
    \centering
    
    \begin{tcolorbox}[colback=gray!5, colframe=gray!60]
    
    \textbf{Input Prompt}
    
    \begin{lstlisting}[breaklines=true]
Given a sentence, identify and extract all named entities of the following types:
{SCHEMA INFORMATION} // SKIP...

The output should follow the following JSON format:
```
[
    {{
        "text": "ENTITY_TEXT",
        "label": "ENTITY_TYPE"
    }}
]
```
Output an empty list if there is no entities in the provided text. Do not include any additional text outside the JSON.

### Input text to analyze:
In February 2008 , Church 's Chicken entered the UK market under the `` Texas Chicken `` name , claiming to have signed up 50 former Dixy Chicken franchisees .
    \end{lstlisting}
    
    \vspace{0.5em}
    
    \textbf{Model Output}
    
    \begin{lstlisting}
[
    {
        "text": "Church 's Chicken",
        "label": "organization-company"
    },
    {
        "text": "Texas Chicken",
        "label": "organization-company"
    },
    {
        "text": "Dixy Chicken",
        "label": "organization-company"
    }
]
    \end{lstlisting}
    
    \end{tcolorbox}
    
    \caption{Example of the input prompt and the corresponding output of the NER task.}
    \label{fig:prompt_example_ner}

\end{figure*}

\begin{figure*}
    \centering
    \begin{tcolorbox}[width=\textwidth,colframe=black,colback=white]
    \begin{lstlisting}[breaklines=true]
Given a sentence, identify and extract all named entities of the following types:
{LABEL_SCHEMA}

The output should follow the following JSON format:
```
[
    {{
        "text": "ENTITY_TEXT",
        "label": "ENTITY_TYPE"
    }}
]
```
Output an empty list if there is no entities in the provided text. Do not include any additional text outside the JSON.
    \end{lstlisting}
    \end{tcolorbox}
    \caption{Instruction prompt for the NER task}
    \label{fig:ner-prompt}
\end{figure*}

\begin{figure*}[t]
    \centering
    \begin{tcolorbox}[width=\textwidth,colframe=black,colback=white]
    \begin{lstlisting}[breaklines=true]
Identify and extract all relations triplets consisting of two entities and their relation from the input text. Each triplet consists of one subject entity, one object entity and their relationship.

Below is the list of relation types to consider:
{RELATION_SCHEMA}

Below is the list of entity types to consider:
{ENTITY_SCHEMA}

The output should be in JSON format as follows:
```
[
    {{
        "subject": {{
            "text": "<text>",
            "label": "<entity_type>"
        }},
        "relation": "<relation_type>",
        "object": {{
            "text": "<text>",
            "label": "<entity_type>"
        }}
    }}
]
```
If no relationship triplets are found, output an empty JSON array: []. Do not include any additional text outside the JSON.
    \end{lstlisting}
    \end{tcolorbox}
    \caption{Instruction prompt for the Relation Extraction task}
    \label{fig:re-prompt}
\end{figure*}

\begin{figure*}
    \centering
    \begin{tcolorbox}[width=\textwidth,colframe=black,colback=white]
    \begin{lstlisting}[breaklines=true]
Given a text, identify and extract information that fills specific slots defined for the task.

The slot types are:
{LABEL_SCHEMA}

The output should follow the following JSON format:
```
[
    {{
        "text": "SLOT_TEXT",
        "label": "SLOT_TYPE"
    }}
]
```
Output an empty list if there is no slot in the provided text. Do not include any additional text outside the JSON.
    \end{lstlisting}
    \end{tcolorbox}
    \caption{Instruction prompt for the Slot Filling task}
    \label{fig:sf-prompt}
\end{figure*}

\begin{figure*}[t]
    \centering
    \begin{tcolorbox}[width=\textwidth,colframe=black,colback=white]
    \begin{lstlisting}[breaklines=true]
Extract all spans of text that express hate speech or offensive content from the given sentence.

The output should follow the following JSON format:
```
[
    "SPAN_TEXT",
]
```
Output an empty list if there is no hate speech or offensive content in the provided text. Do not include any additional text outside the JSON.
    \end{lstlisting}
    \end{tcolorbox}
    \caption{Instruction prompt for the Hate Speech task}
    \label{fig:hate-prompt}
\end{figure*}

\begin{figure*}[t]
    \centering
    \begin{tcolorbox}[width=\textwidth,colframe=black,colback=white]
    \begin{lstlisting}[breaklines=true]
Given a sentence or short passage, identify all offensive spans (arguments), their corresponding targets (if any), and whether each argument is harmful to its target.

Note: The relationships between TARGETs and ARGUMENTs can be one-to-many, many-to-one, or many-to-many. Each triple should reflect a meaningful link between a specific argument and its relevant target, along with a judgment of its harmfulness.

The output should follow the following JSON format:
```
[
    {{
        "argument": "ARGUMENT_TEXT",
        "target": "TARGET_TEXT",
        "harmfulness": "HARMFULNESS"
    }}
]
```
Output an empty list if there is no offensive content in the provided text. Do not include any additional text outside the JSON.
    \end{lstlisting}
    \end{tcolorbox}
    \caption{Instruction prompt for the Target-based Offensive Language Identification task}
    \label{fig:tbo-prompt}
\end{figure*}

\begin{figure*}[t]
    \centering
    \begin{tcolorbox}[width=\textwidth,colframe=black,colback=white]
    \begin{lstlisting}[breaklines=true]
Answer the question based on the provided context. The answer must be extracted from the context. Return a list of one discontiguous span that answers the question.

The output should follow the following JSON format:
```
[
    "SPAN_TEXT",
]
```
If the question cannot be answered based on the context, return an empty list. Do not include any additional text outside the JSON.
    \end{lstlisting}
    \end{tcolorbox}
    \caption{Instruction prompt for the Extractive QA task}
    \label{fig:qa-prompt}
\end{figure*}

\begin{figure*}[t]
    \centering
    \begin{tcolorbox}[width=\textwidth,colframe=black,colback=white]
    \begin{lstlisting}[breaklines=true]
Given a context containing factual information, a question based on the context, and an answer generated by a large language model (LLM), identify and extract all hallucinated text spans in the answer, if any.

The output should follow the following JSON format:
```
[
    "SPAN_TEXT",
]
```
If the answer contains no hallucinations, output an empty list. Do not include any additional text outside the JSON.
    \end{lstlisting}
    \end{tcolorbox}
    \caption{Instruction prompt for the Hallucination Detection task}
    \label{fig:hallucination-prompt}
\end{figure*}

\begin{figure*}[tb]
    \centering
    \begin{tcolorbox}[width=\textwidth,colframe=black,colback=white,left=4pt,right=4pt,top=2pt,bottom=2pt]
    \begin{lstlisting}[breaklines=true,basicstyle=\scriptsize\ttfamily,columns=fullflexible,aboveskip=0pt,belowskip=0pt]
# TASK
Your task is to analyze whether a "Projected Span" in a target language sentence correctly and precisely represents a "Source Label" from an English sentence. You are acting as a linguistic auditor looking for boundary precision.

## INSTRUCTIONS:
Analyze the relationship between the Source Label and the Projected Span by following these steps:

STEP 1: Analysis
1. Exact Translation: Identify the exact translation of the <source language> span in the translated text.
2. Comparison: Compare the exact translation to the <target language> projected span.
3. Character/Word Audit: List any extra characters (punctuation, symbols), extra words (articles, adjectives), or parenthetical additions.
4. Morphological Check: Is the exact translation fused into a larger word due to target language grammar (e.g., suffixes, case markers)?

STEP 2: Categorization
Classify the Projected Span into exactly one of the following categories:
* EXACT_MATCH: The projected span is the same as the exact translation.
* MORPHOLOGICAL_MATCH: The projected span is inside a single word with mandatory grammatical affixes/suffixes.
* BILINGUAL_DUPLICATION: The projected span includes both the target translation AND the original English term (e.g., "coche (car)"), while the exact translation does not.
* SUPERSET_SYNTACTIC: The projected span includes extra leading or trailing functional words (articles like "the/a", prepositions like "of/to").
* SUPERSET_SEMANTIC: The projected span includes extra modifiers or descriptive words (adjectives like "red", "big").
* BOUNDARY_NOISE: The projected span includes adjacent punctuation (commas, quotes, periods) or formatting marks.
* INCOMPLETE: Missing part of the required translation or cuts off a word.
* MISMATCH: The projected span is semantically unrelated or the wrong word entirely.

*Priority Note:* If multiple errors exist, prioritize word-level errors (SEMANTIC/SYNTACTIC/BILINGUAL) over BOUNDARY_NOISE.

## EXAMPLES:

{INCONTEXT-EXAMPLES}

## INPUT DATA:
* <source language> text:
<source text>

* <source language> span: <source span> 

* <target language> translation:
<translated text>

* <target language> projected span: <target span> 

## OUTPUT FORMAT:
<source language> span: <text>
Analysis: <Find the exact translation, compare it to the projected span, analyze the differences (if any), and categorize it into one of the categories above>
Decision: <CATEGORY_NAME>

(Do not add any summary or closing remarks.)
    \end{lstlisting}
    \end{tcolorbox}
    \caption{LLM-as-a-judge prompt}
    \label{fig:judge-prompt}
\end{figure*}

\begin{table*}[t]
    \small
    \centering
    
    \resizebox{0.95\linewidth}{!}{%
    {\renewcommand{\arraystretch}{1}
    \begin{tabular}{clccc}
    \toprule
    \textbf{Category} & \textbf{Dataset} & \textbf{Domain} & \textbf{Task} &  License \\ 
    \midrule
    \multirow{7}{*}{\rotatebox{90}{AI safety}} 
        & WIKIBIAS \citep{zhong-etal-2021-wikibias-detecting}  & Wikipedia & Subjective Biases Detection & CC BY-SA 3.0, GFDL \\
        & TOXICSPANS \citep{pavlopoulos-etal-2022-acl} & Social & Toxic spans detection  & CC0-1.0 license \\
        & TBO \citep{zampieri-etal-2023-target} & Social & Target-based Offensive language identification & CC \\ 
        & Reddit Self Disclosure \citep{dou-etal-2024-reducing} & Social & Self-Disclosure Detection & CC BY-NC-SA 4.0 \\ 
        & HateXplain \citep{mathew2021hatexplain} & Social & Hate Speech Detection  & MIT \\
        & QA-Feeback \citep{wu2023fine} & Open & QA with fine-grained feedback  & Apache-2.0 \\
        & HADES \citep{liu-etal-2022-token} & Wikipedia & Hallucination Detection & MIT \\
        \midrule
    \multirow{6}{*}{\rotatebox{90}{Multimodality}}
        & M-HalDetect \citep{Gunjal2023DetectingAP} & Open & Multimodal Hallucination Detection & CC BY-NC 4.0 \\ 
        & CIN \citep{goel2023you} & Open & Coreference resolution in image narrations & research purpose \\ 
        & M2E2 \citep{li-etal-2020-cross} & News & Multimedia Event Extraction & Unknown \\ 
        & GRAD-f \citep{rasheed2024glamm} & Open & Grounded Conversation Generation & Apache 2.0 \\
        & PNG \citep{gonzalez2021panoptic} & & Panoptic Narrative Grounding & Unknown \\
        & Flickr30k Entities \citep{plummer2015flickr30k} & & Grounded Image Captioning & Unknown \\ 
        \midrule
    \multirow{4}{*}{\rotatebox{90}{\parbox{1.7cm}{\centering Causality/\ Temporality}}} 
        & EventStoryLine \citep{caselli-vossen-2017-event} & News & Event Causal, Temporal RE & CC BY 3.0 \\ 
        & MAVEN-ERE \citep{wang-etal-2022-maven} & Wikipedia & Event coreference, temporal, causal, subevent RE & GPL-3.0 \\ 
        & RECESS \citep{tan-etal-2023-recess} & News & Cause-Effect-Signal Span Detection & CC0-1.0 \\ 
        & SemEval-2020-Task-5 \citep{yang-etal-2020-semeval} & News & Detecting Antecedent and Consequent & CC BY 4.0 \\ 
        \\
        \midrule
    \multirow{13}{*}{\rotatebox{90}{Expert Domain}} 
        & SciER \citep{zhang-etal-2024-scier} & Science & NER, RE & GPL-3.0 \\ 
        & FinEntity \citep{tang-etal-2023-finentity} & Financial & Entity-level Sentiment Classification & ODC-By 1.0 \\ 
        & FIRE \citep{hamad-etal-2024-fire} & Financial & NER, RE & CC-BY-4.0  \\ 
        & MalwareTextDB \citep{lim-etal-2017-malwaretextdb} & Cybersecurity & NER & Unknown \\ 
        & CASIE \citep{satyapanich2020casie} & Cybersecurity & Event Extraction & Unknown \\ 
        & LegalNER \citep{kalamkar-etal-2022-named} & Legal & NER & MIT \\ 
        & PUBMEDM\&M \citep{bai-etal-2021-pre} & Biomedical & NER, RE & MIT \\ 
        & CHEMSYN \citep{bai-etal-2021-pre} & Biomedical & NER, RE & MIT \\ 
        & NeuroTrialNER \citep{doneva-etal-2024-neurotrialner}	& Biomedical & NER & MIT \\
        & ClinicalIE \citep{agrawal-etal-2022-large, moon2014sense} & & & MIT \\
        & \quad- Coreference & Biomedical & Coreference Resolution & - \\
        & \quad- Medication\_Status & Biomedical & Medication Status Extraction & - \\
        & \quad- Medication\_Attr & Biomedical & Medication Attribute Extraction & - \\
        & EBM-NLP \citep{nye2018corpus} & Biomedical & Biomedical Evidence Extraction & Unknown \\
        \midrule
    \multirow{11}{*}{\rotatebox{90}{General domain}}
        & Few-NERD \citep{ding-etal-2021-nerd}	& Wikipedia & Fine-grained NER & CC BY-SA 4.0 \\ 
        & PolicyIE \citep{ahmad-etal-2021-intent} & Web & Slot Filling for Privacy Policies & MIT \\ 
        & MultiSpanQA \citep{li-etal-2022-multispanqa} & Wikipedia & Multi-Span QA & CC BY-SA 4.0 \\ 
        & BELEBELE-EQA \citep{lynn-etal-2025-multiple} & Wikipedia & Extractive	QA & CC BY-SA 4.0 \\ 
        & DocRED \citep{yao-etal-2019-docred} & Wikipedia & Document-Level RE & MIT \\ 
        & CURT \citep{sundriyal-etal-2022-empowering} & Social & Claim Span Identification & Unknown \\ 
        & ElecDeb60to20 \citep{goffredo-etal-2023-argument} & Politic & Fallacy Detection & Unknown \\ 
        & Super-Natural Instruction \citep{supernaturalinstructions} & & & Apache 2.0 \\
        & \quad - Task329 & Wikipedia & Coreference resolution & - \\
        & \quad - Task033 & & Coreference resolution & - \\
        & \quad - Task249 & & Coreference resolution & - \\
    \bottomrule
    \end{tabular}
    }}
    \caption{Collection of English Datasets with span-level annotations}
    \label{tab:all-english-dataset}
\end{table*}

\end{document}